\documentclass[10pt]{article}
\usepackage{iclr2027_conference,times}
\iclrfinalcopy
\usepackage{amsmath,amssymb,amsthm,mathtools}
\usepackage{graphicx,booktabs}
\usepackage{hyperref}
\usepackage{natbib}
\usepackage{tcolorbox}
\usepackage[ruled,vlined]{algorithm2e}
\usepackage{bbm}
\usepackage{wrapfig}
\usepackage{tikz}
\usepackage{subcaption}

\usepackage{enumitem}

\newtheorem{proposition}{Proposition}
\newtheorem{theorem}{Theorem}

\newcommand{\eqdef}{\coloneqq}
\newcommand{\E}{\mathbb{E}}
\newcommand{\KL}{\mathrm{KL}}
\newcommand{\Unif}{\mathrm{Unif}}
\newcommand{\Neff}{N_{\mathrm{eff}}}

\usepackage{acronym}
\acrodef{AI}{Artificial Intelligence}
\acrodef{AR}{Autoregressive}
\acrodef{dLLM}{Diffusion Large Language Model}
\acrodef{ELBO}{Evidence Lower Bound}
\acrodef{GRPO}{Group Relative Policy Optimization}
\acrodef{LLM}{Large Language Model}
\acrodef{MDLM}{Masked Diffusion Language Model}
\acrodef{RL}{Reinforcement Learning}
\usepackage{pgfplots} \pgfplotsset{compat=1.18} \usetikzlibrary{pgfplots.groupplots}
\usepackage{colortbl}  
\newcommand{\g}[1]{\textcolor{green!50!black}{#1}}
\newcommand{\rr}[1]{\textcolor{red!65!black}{#1}}
\definecolor{trainhl}{RGB}{235,242,250}
\newcommand{\hl}[1]{\cellcolor{trainhl}#1}

\usetikzlibrary{arrows.meta,calc}

\definecolor{cdark}{RGB}{25,25,25}
\definecolor{cmid}{RGB}{114,114,114}
\definecolor{cblue}{RGB}{55,138,221}
\definecolor{cbdark}{RGB}{12,68,124}
\definecolor{ccoral}{RGB}{198,74,34}
\definecolor{cfill}{RGB}{237,237,237}

\title{Flexible Reveal-Orders for Reinforcement Learning of Masked Diffusion Language Models}
\author{Fadhel Ayed\thanks{Equal contribution. Correspondence: \texttt{\{fadhel.ayed,tomas.huttebraucker\}@huawei.com}.} , Tom\'as H\"uttebr\"aucker\footnotemark[1] , Mohamed Sana, \\
\textbf{Nicola Piovesan, Tareq Si Salem, Antonio De Domenico} \\
Paris Research Center, Huawei Technologies \\
Boulogne-Billancourt, France \\
}

\date{}

\begin{document}
\maketitle

\begin{abstract}
Masked diffusion language models (MDLMs) have emerged as a promising alternative to autoregressive language models, motivating growing interest in reinforcement learning (RL) to improve their reasoning capabilities. RL for MDLMs, however, requires a tractable surrogate for the intractable order-agnostic likelihood, which marginalizes over a combinatorially large number of possible reveal orders. Existing approaches largely follow two strategies: ELBO-based methods optimize a tractable lower bound, while trajectory-based methods optimize the likelihood along a selected denoising trajectory. In this work, we provide a unified view of these approaches through the distribution over reveal orders underlying the log-likelihood gradient. Specifically, we show that the exact log-likelihood gradient is an average of per-order gradients under the posterior distribution over reveal orders, while ELBO-based and trajectory-based methods correspond to two extremes: a uniform distribution and a Dirac distribution concentrated on a single order, respectively. Motivated by this perspective, we introduce a flexible family of confidence-based distributions over reveal orders that interpolates between these extremes, retaining broad coverage over possible orders while concentrating more weight on plausible ones. Our approach can be integrated into existing RL methods without additional model evaluations. Across mathematical reasoning and planning tasks, confidence-based order measures improve both ELBO-based and trajectory-based RL baselines in most settings under held-out checkpoint selection.
\vspace{-1em}
\end{abstract}

\section{Introduction}\label{sec:intro}
Over the past few years, \acp{LLM} have become the dominant paradigm in \ac{AI}, matching or even surpassing human performance on a wide range of tasks \citep{achiam2023gpt,team2023gemini}. 
While most \acp{LLM} rely on \ac{AR} modeling of language, \acp{dLLM} have recently emerged as a promising alternative \citep{sahoo2024simple,nie2025large,ye2025dream}, with potential advantages such as faster decoding through parallel generation \citep{wu2025fastdllm} and greater flexibility for controllable generation \citep{li2022diffusion}.

Following the release of competitive open-weight \acp{MDLM} \citep{ye2025dream,nie2025large}, a growing body of work has sought to improve their capabilities by adapting post-training algorithms originally developed for \ac{AR} models \citep{zhu2025llada,zhao2025d1}. Among these algorithms, \ac{RL} is the standard approach for improving the reasoning capabilities of \acp{LLM}, leading to substantial gains on mathematics and coding benchmarks \citep{shao2024deepseek,guo2025deepseek}. However, adapting \ac{RL} to \acp{dLLM} is non-trivial, since algorithms such as \ac{GRPO} \citep{shao2024deepseek} rely on the ratio of generation likelihoods. While this likelihood can be computed straightforwardly for \ac{AR} models, it is intractable for \acp{dLLM} because it requires evaluating all possible denoising trajectories, whose number grows combinatorially with sequence length. Therefore, most works replace the intractable likelihood with tractable surrogates. Depending on the surrogate chosen, these methods fall into two broad families.
\Ac{ELBO}-based methods \citep{zhu2025llada,rojas2025gdpo,ou2026espo} optimize a lower bound on the likelihood, whereas trajectory-based methods \citep{zhan2025agrpo,wang2025tracerl,wang2026d} use the likelihood of the denoising path realized during generation.

In this work, we show that these two families admit a unified view through the distribution over reveal orders used to compute their gradients. Specifically, \ac{ELBO}-based methods average per-order gradients under a uniform distribution, whereas trajectory-based methods evaluate the gradient under a Dirac measure concentrated on a single order. This reveals a complementary trade-off: the former retain broad coverage over reveal orders but weight them equally, while the latter focus on a generation-relevant order but consider only a single trajectory. In contrast, the exact likelihood gradient averages per-order gradients under the posterior over reveal orders, which assigns greater weight to orders under which the response is more likely. Motivated by this perspective, we introduce a flexible family of confidence-based order measures that interpolates between these extremes, aiming to retain broad coverage over reveal orders while concentrating more weight on plausible ones. We show how these measures can be incorporated into both \ac{ELBO}-based and trajectory-based \ac{RL} without additional computational cost. We instantiate our approach in a state-of-the-art method from each family and demonstrate improvements across mathematical reasoning and planning tasks.

Concretely, our contributions are as follows:
\begin{itemize}[leftmargin=2em]
    \item We provide a unified perspective on RL for masked diffusion language models through the distribution over reveal orders. We show that the exact likelihood gradient averages per-order gradients under the posterior over reveal orders, while ELBO-based and trajectory-based methods correspond, respectively, to a uniform measure and a Dirac measure on a selected trajectory.

    \item Motivated by this perspective, we introduce a flexible family of confidence-based order measures that interpolates between the uniform and single-trajectory extremes, aiming to retain broad coverage over reveal orders while concentrating more weight on plausible ones. We show how to integrate it into existing methods without additional model evaluations.

    \item We validate our approach on mathematical reasoning and planning tasks, demonstrating improvements in both ELBO-based and trajectory-based RL under equal compute.
\end{itemize}

\section{Background}\label{sec:setup}
\subsection{Diffusion Language Models}

\acfp{MDLM} generate text by progressively revealing tokens on a fixed generation canvas. Given an input prompt $x$, the model starts from a sequence of $L$ mask tokens, $y^{[\mathrm{M}]} = (\texttt{[M]},\dots,\texttt{[M]})$, and generates the response over $T$ denoising steps. At each step $t$, it predicts a distribution over the vocabulary at every still-masked position. A subset of these positions is then selected, unmasked, and fixed for the remaining steps. Repeating this process leads to the final response $y=(y_1,\dots,y_L)$.

During pre-training, the model learns to reverse the standard absorbing-mask process, where positions are masked independently according to the same time-dependent schedule \citep{sahoo2024simple,nie2025large}. Equivalently, one may associate each position with an i.i.d. continuous reveal time. Ties
then occur with probability zero, inducing a uniform distribution over the
$L!$ possible one-at-a-time reveal orders. The resulting training objective is an \ac{ELBO} on the model log-likelihood, which admits the following any-order form \citep{ou2026espo}:
\begin{equation}\label{eq:mdlm_loss}
    \mathcal{L}_{\text{ELBO}}(\theta) = L\E_{\ell \sim \Unif(\{1, \dots, L\})}\,\E_{m_\ell\sim\Unif(\mathcal M_\ell)}\left[\frac{1}{\ell}\sum_{i=1}^{L} m_{\ell,i} \log p_\theta\big(y_i \mid y_{m_{\ell}}, x\big)\right],
\end{equation}
where $\ell$ denotes the number of masked tokens, $\mathcal M_\ell$ the set of masks with $\ell$ masked positions, $m_{\ell,i}\in\{0,1\}$ indicates whether position $i$ is masked, $y_{m_\ell}$ is the response with mask $m_\ell$ applied and $p_\theta\big(y_i \mid y_{m_{\ell}}, x\big)$ denotes the model's conditional of token $y_i$ given the tokens revealed under mask $m_\ell$ and the prompt $x$. 

\subsection{Reinforcement Learning for LLMs}
\acf{RL} with verifiable rewards has become a widely used approach to improve the reasoning capabilities of \acp{LLM}, driving substantial gains on mathematics and coding benchmarks \citep{shao2024deepseek,guo2025deepseek,lambert2024tulu}.
In this setting, an \ac{LLM} is treated as a policy $\pi_\theta(y \mid x)$ that maps a prompt $x$ to a response $y$, and a reward $r(x,y)$ scores responses automatically, for instance by checking the correctness of a final answer.
The objective is to maximize the expected reward $\E_{y \sim \pi_\theta(\,\cdot\, \mid x)}[r(x,y)]$.  Since the reward itself is not differentiable with respect to $\theta$, policy-gradient methods move the derivative onto the policy \citep{williams1992simple}, giving
\begin{equation}\label{eq:policy_gradient}
    \nabla_\theta \, \E_{y \sim \pi_\theta(\,\cdot\, \mid x)}\big[r(x,y)\big]
    = \E_{y \sim \pi_\theta(\,\cdot\, \mid x)}\big[r(x,y) \, \nabla_\theta \log \pi_\theta(y \mid x)\big].
\end{equation}
Equation~\eqref{eq:policy_gradient} therefore requires evaluating the sequence-level score $\nabla_\theta\log\pi_\theta(y\mid x)$.

\subsection{Sequence likelihood for \acp{dLLM}}
Using \ac{RL} algorithms on \acp{dLLM} requires access to the likelihood $\pi_\theta(y\mid x)$. However a \ac{dLLM} does not directly provide the likelihood of a generation, but only the conditionals associated with a given denoising trajectory. This trajectory, or unmasking order, is denoted by $\sigma=(\sigma_1,\sigma_2,\ldots,\sigma_L)$, where $\sigma_t$ is the position of the token revealed at step $t$.
Writing $y_{\sigma_{<t}}$ for the sequence in which only the positions in $\{\sigma_1,\sigma_2,\ldots\sigma_{t-1}\}$ are revealed and the remaining ones are masked, the model provides the conditionals $p_\theta(y_i \mid y_{\sigma_{<t}}, x)$ for every masked position $i$.
Chaining these conditionals along $\sigma$ defines the per-order likelihood of the response $y$,
\begin{equation}\label{eq:order_likelihood}
    \pi_\theta^\sigma(y \mid x) = \prod_{t=1}^{L} p_\theta\big(y_{\sigma_t} \mid y_{\sigma_{<t}}, x\big),
\end{equation}
Marginalizing the latent reveal order yields the sequence likelihood \citep{hoogeboom2022autoregressive},
\begin{equation}\label{eq:true_likelihood}
    \pi_\theta(y \mid x)
    = \E_{\sigma \sim \Unif(S_L)}\big[\pi_\theta^\sigma(y \mid  x)\big]
    = \frac{1}{L!} \sum_{\sigma \in S_L} \pi_\theta^\sigma(y \mid x),
\end{equation}
where $S_L$ is the set of permutations of $\{1, \dots, L\}$, and $\Unif(S_L)$ is the uniform distribution over it. 

\begin{figure}[t]
\centering
\providecommand{\figscale}{.9}%

\resizebox{\figscale\textwidth}{!}{%
\begin{tikzpicture}[
  font=\small,
  mk/.style={draw=cdark!55,fill=cfill,rounded corners=1.5pt,
             minimum width=0.62cm,minimum height=0.44cm,inner sep=0pt,
             font=\footnotesize,text=cdark},
  rv/.style={draw=cblue,fill=cblue!20,rounded corners=1.5pt,
             minimum width=0.62cm,minimum height=0.44cm,inner sep=0pt,
             font=\footnotesize,text=cbdark},
  dn/.style={-{Straight Barb[length=2.8pt,width=3.4pt]},draw=cdark,line width=0.6pt},
  fan/.style={draw=cdark!55,line width=0.5pt},
  cp/.style={text=cdark,font=\footnotesize},
  stp/.style={text=cdark,font=\footnotesize,anchor=east},
]

\node[text=cdark] at (5.15,-0.35) {\textbf{The intractable likelihood and its tractable surrogates}};

\node[text=cdark] at (5.15,-1.10)
  {$\log\pi_\theta(y\mid x)\;=\;\log\mathbb{E}_{\sigma}\!\left[\pi_\theta^{\sigma}(y\mid x)\right]$};
\node[cp] at (5.15,-1.62) {$L!$ reveal orders};

\draw[fan] (5.15,-1.95) -- (5.15,-2.50);
\draw[fan] (3.00,-2.50) -- (7.30,-2.50);
\draw[fan] (3.00,-2.50) -- (3.00,-2.90);
\draw[fan] (7.30,-2.50) -- (7.30,-2.90);
\node[text=cmid,font=\scriptsize,fill=white,inner sep=2pt] at (5.15,-2.50) {tractable surrogates};

\node[text=cdark] at (3.00,-3.22) {\textbf{Trajectory-based}};
\node[text=cdark,anchor=base] at (3.00,-3.86) {$\log\pi_\theta^{\hat\sigma}$};

\node[stp] at (1.54,-4.35) {step $0$};
\node[mk] at (1.95,-4.35) {[M]};
\node[mk] at (2.65,-4.35) {[M]};
\node[mk] at (3.35,-4.35) {[M]};
\node[mk] at (4.05,-4.35) {[M]};

\draw[dn] (3.00,-4.57) -- (3.00,-4.83);

\node[stp] at (1.54,-5.05) {step $1$};
\node[mk] at (1.95,-5.05) {[M]};
\node[rv] at (2.65,-5.05) {$y_2$};
\node[mk] at (3.35,-5.05) {[M]};
\node[mk] at (4.05,-5.05) {[M]};

\node[text=cdark] at (3.00,-5.52) {$\vdots$};

\node[stp] at (1.54,-6.00) {step $L$};
\node[rv] at (1.95,-6.00) {$y_1$};
\node[rv] at (2.65,-6.00) {$y_2$};
\node[rv] at (3.35,-6.00) {$y_3$};
\node[rv] at (4.05,-6.00) {$y_4$};

\node[text=cdark] at (3.00,-6.80) {$O(L)$ model evaluations};

\node[text=cdark] at (7.30,-3.22) {\textbf{ELBO-based}};
\node[text=cdark,anchor=base] at (7.30,-3.86) {$\mathbb{E}_{\sigma}\!\left[\log\pi_\theta^{\sigma}\right]$};

\node[rv] at (6.25,-4.35) {$y_1$};
\node[mk] at (6.95,-4.35) {[M]};
\node[mk] at (7.65,-4.35) {[M]};
\node[rv] at (8.35,-4.35) {$y_4$};

\draw[dn] (7.30,-4.57) -- (7.30,-4.88);

\node[rv] at (6.95,-5.10) {$y_2$};
\node[rv] at (7.65,-5.10) {$y_3$};

\node[cp,align=center] at (7.30,-5.95) {one random mask;\\all masked positions\\scored at once};

\node[text=cdark] at (7.30,-6.80) {1 model evaluation};

\node[text=cdark] at (13.40,-2.35) {\textbf{Unifying perspective: the gradient}};

\node[text=cdark] at (13.40,-3.00)
  {$g_\nu \;=\; \mathbb{E}_{\sigma\sim\nu}\!\left[\nabla_\theta\log\pi_\theta^{\sigma}(y\mid x)\right]$};

\node[text=cdark,font=\footnotesize] at (13.40,-3.55)
  {Exact: $\nabla_\theta\log\pi_\theta(y\mid x)=g_{q_\theta(\cdot\mid y,x)}$ };

\node[anchor=south,text=cdark] at (10.60,-4.38) {$\tau\to 0$};
\node[anchor=south,text=cdark] at (16.20,-4.38) {$\tau\to\infty$};

\draw[cdark,line width=1.0pt] (10.60,-4.60) -- (16.20,-4.60);
\draw[cdark,line width=1.0pt] (10.60,-4.46) -- (10.60,-4.74);
\draw[cdark,line width=1.0pt] (16.20,-4.46) -- (16.20,-4.74);
\draw[ccoral,line width=1.0pt] (13.40,-4.48) -- (13.40,-4.72);

\node[anchor=north,align=center,text=cdark] at (10.60,-4.73)
  {$\delta_{\hat\sigma}$\\[-1pt]{\footnotesize trajectory}};
\node[anchor=north,align=center,text=ccoral] at (13.40,-4.73)
  {$q^{\tau}_{c}$ (ours)\\[-1pt]{\footnotesize confidence-based}};
\node[anchor=north,align=center,text=cdark] at (16.20,-4.73)
  {$\mathrm{Unif}(S_L)$\\[-1pt]{\footnotesize ELBO}};

\end{tikzpicture}%
}
\caption{Reveal orders unify ELBO-based and trajectory-based RL for MDLMs. \emph{Left:} log-likelihood surrogates; $\hat\sigma$ is the order realized during generation, blue cells are revealed and grey cells masked. \emph{Right:} the gradient as an expectation under a measure $\nu$ over reveal orders. $\nu=q_\theta(\cdot\mid y,x)$ is exact but intractable; $q_c^\tau$ interpolates between the trajectory Dirac and uniform ELBO measures.}
\label{fig:order-measures}
\vspace{-1em}
\end{figure}
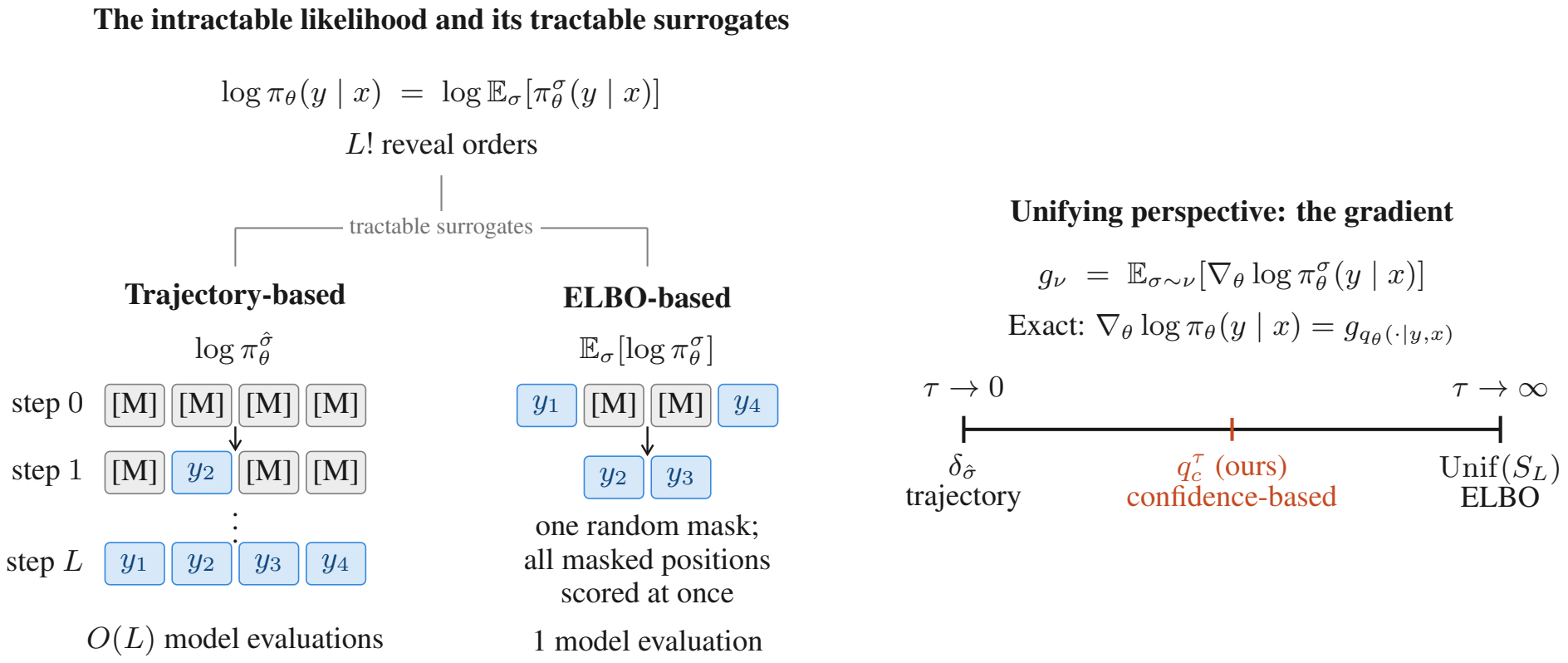

Evaluating \eqref{eq:true_likelihood} requires summing over all $L!$ orders, and is therefore intractable for any realistic response length. Therefore, \ac{RL} methods for \acp{dLLM} optimize tractable surrogates of \eqref{eq:true_likelihood}. As shown in Figure \ref{fig:order-measures}, these methods can be broadly categorized in two main families: \ac{ELBO}-based and trajectory-based approaches.

\paragraph{\Ac{ELBO}-based methods:}
A first approach uses the objective already employed during pre-training, \eqref{eq:mdlm_loss}, as a surrogate for the sequence log-likelihood. Written in terms of reveal orders,
\begin{equation}\label{eq:elbo_orders}
\mathcal{L}_{\mathrm{ELBO}}(\theta)
=
\E_{\sigma\sim\Unif(S_L)}
\big[\log \pi_\theta^\sigma(y\mid x)\big]
\leq
\log \E_{\sigma\sim\Unif(S_L)}
\big[\pi_\theta^\sigma(y\mid x)\big]
=
\log \pi_\theta(y\mid x),
\end{equation}
where the inequality follows from Jensen's inequality. Thus, the ELBO moves the expectation over reveal orders outside the logarithm. Marginalizing over the next reveal and regrouping by the number of masked positions yields the familiar mask-based form in \eqref{eq:mdlm_loss}, which requires only a single forward pass per Monte Carlo sample. This computational efficiency is a key advantage of ELBO-based methods. Methods such as VRPO \citep{zhu2025llada}, GDPO \citep{rojas2025gdpo}, and ESPO \citep{ou2026espo} build on this ELBO surrogate, differing mainly in the construction and variance reduction of their policy-gradient estimators.

\paragraph{Trajectory-based methods.} A second approach is to avoid the marginalization over reveal orders altogether. Rather than evaluating the log-sum over the intractable many possible orders, trajectory-based methods select a single meaningful trajectory $\hat \sigma$, often taken to be the realized denoising order during generation. This replaces the intractable marginalization with a single trajectory objective 
\begin{equation}\label{eq:trajectory}
\log \pi_\theta^{\hat{\sigma}}(y\mid x) = \sum_{t=1}^L \log p_\theta\big(y_{\hat{\sigma}_t} \mid y_{\hat{\sigma}_{<t}},x\big).
\end{equation}
Each term conditions on a different partially revealed sequence, requiring $O(L)$ model evaluations. In practice, these methods often reduce the number of denoising steps through multi-token updates or step merging, but still require substantially more model evaluations than the single-forward-pass ELBO objective. Methods such as AGRPO \citep{zhan2025agrpo}, TraceRL \citep{wang2025tracerl}, EGSPO \citep{kunde2026egspo}, and d2-StepMerge \citep{wang2026d} follow this trajectory-based paradigm.

\section{A Unified View of Likelihood Gradients for \Acp{dLLM}}
\label{sec:unified}
Although \ac{ELBO}-based and trajectory-based methods are conceptually different surrogates of the log-likelihood, their gradients admit a common form, under which both families and the exact gradient are special cases.
We start by the observation that using Fisher Identity, the gradient of the order-agnostic log-likelihood \eqref{eq:true_likelihood} can be rewritten as an average of the per-order gradients, weighted by the likelihood of $y$ under each reveal order. Formally:

\begin{proposition}[Posterior gradient]\label{prop:posterior-gradient}
Denote $ q_\theta(\sigma\mid y,x) \eqdef \frac{\pi_\theta^\sigma(y\mid x)}{\sum_{\sigma'\in S_L}\pi_\theta^{\sigma'}(y\mid x)}.$
The gradient of the order-agnostic log-likelihood \eqref{eq:true_likelihood} satisfies
\begin{equation}\label{eq:true}
\nabla_\theta\log\pi_\theta(y\mid x)
=
\E_{\sigma\sim q_\theta(\,\cdot\,\mid y,x)}
\left[
\nabla_\theta\log\pi_\theta^\sigma(y\mid x)
\right].
\end{equation}
\end{proposition}

The exact gradient is thus an expectation of per-order gradients, taken under the posterior $q_\theta(\sigma \mid y, x)$, which assigns to each order a weight proportional to the likelihood it gives to $y$.
The gradients of the two families of surrogates take the same form under a different distribution over orders. For the \ac{ELBO} \eqref{eq:elbo_orders}, and for the likelihood of a realized order $\hat{\sigma}$ \eqref{eq:trajectory}, we have respectively
\begin{equation}
    \nabla_\theta\mathcal{L}_{\text{ELBO}}= \E_{\sigma\sim\Unif(S_L)}
\big[\nabla_\theta\log \pi_\theta^\sigma(y\mid x)\big], \quad \nabla_\theta\log \pi_\theta^{\hat{\sigma}}(y\mid x) = \E_{\sigma\sim\delta_{\hat{\sigma}}}\left[ \nabla_\theta \log \pi^\sigma_\theta (y\mid x) \right]
\end{equation}
where $\delta_{\hat{\sigma}}$ is the point mass at $\hat{\sigma}$. Hence, from the gradient perspective, the exact likelihood, ELBO, and trajectory-based approaches can all be expressed as
\begin{equation}\label{eq:gnu}
g_\nu \eqdef \E_{\sigma\sim\nu} \left[ \nabla_\theta\log\pi_\theta^\sigma(y\mid x) \right]
\end{equation}
for a given distribution over orders $\nu$. ELBO-based and trajectory-based families represent two opposite choices: $\Unif(S_L)$ weights all orders equally, whereas a Dirac measure commits to a single order. The exact likelihood gradient instead uses the posterior $q_\theta$, which weights orders according to the likelihood they assign to the response. In Figure \ref{fig:order-measures}, we show the unifying perspective in terms of the gradient, in which ELBO-based, trajectory-based and the exact gradient are special cases differentiated by the selected order distribution. Unfortunately, the posterior distribution $q_\theta$ is not directly usable, since its normalizer is an intractable sum, also required to compute \eqref{eq:true_likelihood}. 

\subsection{Confidence-based measure for order sampling}

Motivated by this unifying perspective, we look for a family of distributions over reveal orders that interpolates between the uniform and the trajectory-based extremes.
We propose a one-parameter family of confidence measures, defined as follows. Given a mask $m\in\{0,1\}^L$, a temperature $\tau>0$ and a masked token $i$, we define
\begin{equation}\label{eq:confidence-measure}
q_{c,i}^\tau(m)
\eqdef
\frac{p_\theta(y_i\mid y_m,x)^{1/\tau}}
{\sum_{j=1}^L m_j p_\theta(y_j\mid y_m,x)^{1/\tau}}.
\end{equation}
An order $\sigma$ is then constructed by sequentially sampling the next reveal position $\sigma_t$ according to
\begin{equation}\label{eq:order-sampling}
\sigma_t\sim\mathrm{Categorical}\big(q_c^\tau(m_{\sigma_<t})\big),
\end{equation}
that is, among the currently masked positions, proportionally to the confidence the model assigns to the realized token at that position, tempered by $\tau$. Applied sequentially, \eqref{eq:order-sampling} induces a distribution over reveal orders, which we also denote by $q_c^\tau$.

The temperature controls where this distribution sits between the two extremes. As $\tau\to\infty$, the exponent $1/\tau$ vanishes and all masked positions receive the same score, so the next position is drawn uniformly among them and $q_c^\tau$ converges to $\Unif(S_L)$.
As $\tau\to 0$, the measure concentrates on the highest-confidence position at each step, yielding a point mass on the greedy confidence order. This order closely matches the one realized during generation, since the default LLaDA sampler also reveals the highest-confidence position at each step.\footnote{Our measure uses the confidence assigned to the realized token, whereas the sampler uses the confidence of its current proposal.}

While $q_c^\tau$ interpolates flexibly between the measures used in the literature, nothing guarantees that it approximates the posterior $q_\theta$ better than they do. We therefore characterize in Appendix~\ref{app:confidence} the exact condition under which some finite $\tau$ brings $q_c^\tau$ closer to $q_\theta$ than the uniform measure: the orders the posterior favors must reveal confident tokens first more often than uniformly random orders do. The condition is easy to interpret and intuitive which further motivates our choice of measure family.

\subsection{Order-distribution-aware estimators}
Our aim is to use the proposed distribution $q_c^\tau$ to build new estimators of the log-likelihood gradient.
Existing methods, however, differ not only in the distribution over orders they use, but also in how the resulting estimator is implemented.
In this section we show how $q_c^\tau$ can be combined with either implementation.

\paragraph{Tractable marginalization for \ac{ELBO}-based methods.}
Unlike the exact posterior $q_\theta$, whose conditionals require marginalizing over all possible continuations, $q_c^\tau$ is defined sequentially: given the current mask, the distribution of the next revealed position is available directly from \eqref{eq:confidence-measure}.
The next reveal can therefore be marginalized exactly.
Decomposing the per-order gradient over reveal steps gives
\begin{align}
g_{q_c^\tau}
&=
\E_{\sigma\sim q_c^\tau}
\left[
\sum_{t=1}^L
\nabla_\theta \log p_\theta\bigl(y_{\sigma_t}\mid y_{\sigma_{<t}},x\bigr)
\right] \nonumber\\
&=
\sum_{t=1}^L
\E_{\sigma_{<t}}
\left[
\sum_{i=1}^L
\E_{\sigma_t\mid\sigma_{<t}}\bigl[\mathbbm{1}\{\sigma_t=i\}\bigr]\,
\nabla_\theta \log p_\theta\bigl(y_i\mid y_{\sigma_{<t}},x\bigr)
\right].
\end{align}
The conditional at step $t$ depends on the prefix $\sigma_{<t}$ only through the set of positions revealed so far, and not through the order in which they were revealed, so the prefix can be summarized by its induced mask. This allows us to rewrite the equation in terms of masks rather than order, mimicking the \ac{ELBO} objective \eqref{eq:mdlm_loss}.
Let $\ell=L-t+1$ be the number of positions still masked. The expectation over prefixes then becomes an expectation over masks, and conditional on $m_{\ell}$ the probability that position $i$ is revealed next is $q_{c,i}^\tau(m_{\ell})$. Hence
\begin{align}
g_{q_c^\tau}
&=
\sum_{\ell=1}^L
\E_{m_{\ell}}
\left[
\sum_{i=1}^L
m_{\ell,i}\, q_{c,i}^\tau(m_{\ell})\,
\nabla_\theta \log p_\theta(y_i\mid y_{m_{\ell}},x)
\right]
\nonumber\\
&=
L\,\E_{\ell\sim\Unif\{1,\ldots,L\}}\,\E_{m_{\ell}}
\left[
\sum_{i=1}^L
m_{\ell,i}\, q_{c,i}^\tau(m_{\ell})\,
\nabla_\theta \log p_\theta(y_i\mid y_{m_{\ell}},x)
\right].
\label{eq:marginalized-gradient}
\end{align}
Equation~\eqref{eq:marginalized-gradient} mirrors the standard marginalized \ac{ELBO}, with the uniform weight $1/\ell$ replaced by the confidence weights $q_{c,i}^\tau(m_\ell)$. For a given mask, both the confidence weights and token probabilities are obtained from the same forward pass, so computing the confidence weights requires no additional model evaluation. As $\tau\to\infty$, the weights become uniform and the standard marginalized \ac{ELBO} is recovered.

\paragraph{Trajectory-based estimation.}
Alternatively, $q_c^\tau$ can be used directly as an order sampler. Starting from the fully masked response, successive reveal positions are sampled from $q_c^\tau$ until a complete order $\sigma\sim q_c^\tau$ is obtained, and the gradient is evaluated along this trajectory.

This separates the choice of order measure from the choice of estimator: $q_c^\tau$ can be used either through the marginalized construction above or with trajectory-level estimators such as d2-StepMerge \citep{wang2026d}.

\section{The Choice of Measure}\label{sec:measure}

Having made the order measure flexible, the natural question that follows is how to choose it.  To guide this choice, we develop a practical heuristic for screening candidate values of $\tau$ before RL. For any full-support measure $\nu$, the gap between its associated gradient $g_\nu$ and the true gradient $g_{q_\theta}$ can be bounded by two factors: the mismatch between $\nu$ and $q_\theta$, and the spread of per-order gradients under $\nu$.

\begin{proposition}[Gap of a measure]\label{thm:gap}
For every $\nu$ with full support,
\begin{equation}\label{eq:bound}
\big\|g_\nu-\nabla_\theta\log\pi_\theta(y)\big\| \le \sqrt{\chi^2(q_\theta\|\nu)}\;\,s_\nu,
\qquad
s_\nu^2\eqdef\E_{\sigma\sim\nu}\big\|\nabla_\theta\log\pi_\theta^\sigma(y)-g_\nu\big\|^2,
\end{equation}
\end{proposition}
The bound is the product of two terms. The divergence $\chi^2(q_\theta\|\nu)=\E_\nu[(q_\theta/\nu)^2]-1$ measures how far the candidate measure sits from the posterior over orders; it is large when the two disagree about which orders are likely. The dispersion $s_\nu$ is the spread of the per-order gradients around their mean, i.e. how much the gradient actually depends on the order. For the ELBO, $\nu=\Unif(S_L)$, which is well aligned with the true gradient when $q_\theta$ is close to uniform, i.e., when the model is relatively insensitive to the reveal order.

Proposition~\ref{thm:gap} identifies two sources of error. We focus on the measure mismatch $\chi^2(q_\theta \|\nu)$, which depends only on scalar order likelihoods, whereas estimating $s_\nu$ requires the dispersion of high-dimensional gradients and is substantially less practical. However, since the posterior $q_\theta$ is itself unavailable, this divergence cannot be evaluated directly. Instead, we use the following equivalent large-sample diagnostic.
\begin{proposition}[Effective sample size]\label{prop:ess}
Let $\sigma_1,\ldots,\sigma_K\sim\nu$ and define the self-normalized
importance weights
\[ 
w_k = \frac{\pi_\theta^{\sigma_k}(y)/\nu(\sigma_k)}{\sum_{j=1}^K \pi_\theta^{\sigma_j}(y)/\nu(\sigma_j)}.
\]
With $\Neff=(\sum_k w_k)^2/\sum_k w_k^2$,
\begin{equation}\label{eq:ess}
\Neff/K \xrightarrow{\ K\to\infty\ }  \frac{1}{1+\chi^2(q_\theta\|\nu)}.
\end{equation}
\end{proposition}
$\Neff$ is the standard importance-sampling diagnostic \citep{kong1992note,owen2013monte}. Equation~\eqref{eq:ess} states that its asymptotic value is \emph{exactly} the divergence of Proposition \ref{thm:gap}, written on a bounded scale. Throughout, we use $\Neff/K\in(0,1]$ as the bounded, readable image of $\chi^2$.

For block diffusion models, the sequence-level mismatch compounds multiplicatively across blocks, making full-sequence ESS difficult to estimate reliably. We therefore compute ESS blockwise, matching the granularity of the sampler; the corresponding factorization is derived in Appendix~\ref{app:block-ess}.

\paragraph{Screening the measure.}
The ESS controls only the first factor in Proposition \ref{thm:gap}. Since $\chi^2(q_\theta \| \nu)$ and the dispersion $s_\nu$ vary in opposite directions with $\tau$ (the divergence grows as $\nu$ becomes more concentrated while the dispersion shrinks), minimizing the divergence alone does not minimize the bound. Therefore, we use the average block-level ESS to screen candidate values of $\tau$ before RL, avoiding optimization runs for poorly matched measures.

\section{Experiments}\label{sec:experiments}

\subsection{Choice of temperature $\tau$}

We first use the ESS diagnostic to select the temperatures considered during RL. We estimate block-level ESS on the base LLaDA model using $K=32$ sampled orders for 32 generated responses from each task: GSM8K \citep{cobbe2021gsm8k}, MATH500 \citep{lightman2023verify}, Countdown, and Sudoku. Responses have length $L=256$ and are evaluated in blocks of length $32$. Following the step-merging approximation of \citet{wang2026d}, we merge $s=4$ reveal steps, reducing the cost from $L$ to $L/s=64$ model evaluations per sampled order.

\begin{figure}[t]
\centering
\begin{subfigure}[t]{0.45\linewidth}
  \centering
  \includegraphics[width=.8\linewidth]{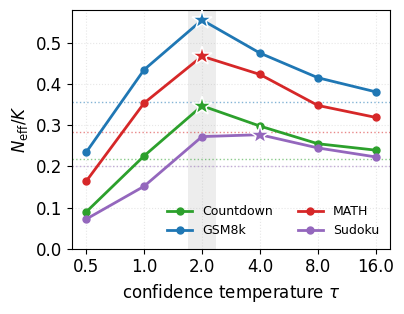}
  \caption{Mean $\mathrm{ESS}_c/K$ under the confidence measure (higher is better); dotted lines give the uniform measure $\mathrm{ESS}$.}
  \label{fig:tau-ess}
\end{subfigure}
\begin{subfigure}[t]{0.45\linewidth}
  \centering
  \includegraphics[width=.8\linewidth]{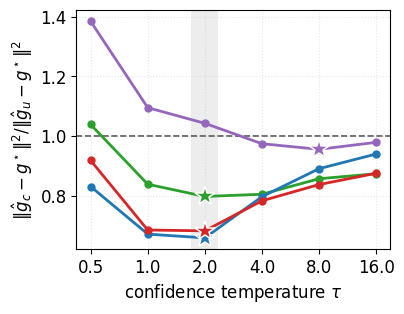}
  \caption{$L_2$ distance of the confidence-ordered gradient to the reference $g^\star$, relative to the ELBO at matched $K$ and segmentation (lower is better).}
  \label{fig:tau-grad}
\end{subfigure}
\caption{Temperature screening. Frozen LLaDA-8B generations; stars mark each curve's optimum. Selecting $\tau$ by maximum ESS recovers the error-minimising $\tau$ on three of four tasks, and costs $0.02$ in error ratio on the fourth.}
\label{fig:tau}
\vspace{-1em}
\end{figure}

Figure~\ref{fig:tau-ess} reports ESS across temperatures from $0.5$ to $16$. The profiles peak near $\tau=2$ on all four tasks, suggesting that an intermediate confidence measure is better matched to the order posterior than either more concentrated or more uniform measures. Since the profiles are relatively flat around their maxima, ESS identifies a favorable region rather than a single optimal temperature.

As discussed in Section~\ref{sec:measure}, ESS is intended as a heuristic for screening measures whose gradients are expected to be closer to the exact likelihood gradient. We therefore test this connection directly. On 64 blocks per task, we compare each candidate gradient at matched $K=4$ to a high-fidelity reference $g^\star$ constructed from $K_{\mathrm{ref}}=64$ held-out samples; details are given in Appendix~\ref{app:grad}, and the same measurement for the practical
$\tau$-ESPO gradient in Appendix~\ref{app:practical-grad}. As shown in Figure~\ref{fig:tau-grad}, the temperature maximizing ESS also minimizes the measured gradient error on three of the four tasks, and is within $0.02$ of the minimum error ratio on the fourth. This supports the intended use of ESS as a cheap screening heuristic: it requires only the forward evaluations used to score orders, whereas constructing $g^\star$ requires $K_{\mathrm{ref}}$ backward passes per block. We therefore select $\tau\in\{1,2,4\}$ for RL.

\subsection{Experimental Setup}\label{subsec:exp_setup}
\paragraph{ELBO-based methods.}We evaluate our measure in the ELBO-based setting using ESPO \citep{ou2026espo} as our baseline. In principle, Equation \eqref{eq:marginalized-gradient} requires the intermediate mask $m_\ell$ to be sampled from the distribution induced by $q_c^\tau$. Sampling from this distribution, however, requires sequentially following $q_c^\tau$ across reveal steps, and therefore multiple model evaluations, losing the main computational advantage of the ELBO-based objective. Moreover, the distribution over intermediate mask states is often part of the estimator and variance-reduction design in ELBO-based methods; it can differ substantially across methods \citep{ou2026espo,wang2025spg}. We therefore retain the baseline mask-state sampling procedure and apply $q_c^\tau$  conditionally on the sampled mask. Concretely, we build directly on the open-source ESPO training and evaluation code and leave its coupled mask-state sampling procedure unchanged (see \cite{ou2026espo} for more details). The only modification is to replace the uniform weight $1/\ell$ over masked positions with the confidence weights of \eqref{eq:confidence-measure}. Thus, for a sampled mask $m$, we replace
\[
\sum_{i=1}^L \frac{1}{\ell} m_{\ell,i}
\log p_\theta(y_i\mid y_m,x)
\qquad\text{with}\qquad
\sum_{i=1}^L
\operatorname{sg}\!\left[q_{c,i}^\tau(m)\right]
m_{\ell,i}
\log p_\theta(y_i\mid y_m,x),
\]
where $\operatorname{sg}$ denotes stop-gradient. Both the confidence weights and token probabilities are obtained from the same forward pass, so the modification incurs no additional model-evaluation cost over ESPO. We retrain both the ESPO baseline and our $\tau$-ESPO extension under a matched compute budget, the hyperparameters and further training details are given in Appendix~\ref{sec:exp_details_espo}.

\paragraph{Trajectory-based.}For the trajectory-based setting, we use d2-StepMerge~\citep{wang2026d} as the baseline.
Evaluating the trajectory likelihood \eqref{eq:trajectory} exactly requires $L$ model evaluations, one per reveal step.
d2-StepMerge reduces this cost by partitioning the denoising path into $N$ segments of equal length and scoring all tokens of a segment in parallel, conditioned on the state at the start of that segment.
Formally, assuming that the generation length $L$ is a multiple of $N$, let $S = L/N$ be the segment length and, for an order $\sigma$, let $t(i)$ denote the step at which position $i$ is revealed, i.e. $\sigma_{t(i)}=i$. Position $i$ then belongs to segment $n(i) = \lceil t(i)/S \rceil$, and the resulting estimator of the trajectory log-likelihood is
\begin{equation}\label{eq:d2stepmerge}
    \log \hat\pi_\theta^{\sigma,N}(y \mid x)
    = \sum_{i=1}^{L} \log p_\theta\big(y_i \mid y_{\sigma_{<(n(i)-1)S+1}}, x\big),
\end{equation}
where all tokens of a segment share the same conditioning sequence and are therefore scored with a single model evaluation.
This reduces the cost from $L$ to $N$ evaluations, and \eqref{eq:trajectory} is recovered exactly when $N = L$. We apply our method on top of d2-StepMerge by replacing the realized denoising path $\hat\sigma$ with an order sampled from the confidence-based measure, while leaving the estimator \eqref{eq:d2stepmerge} unchanged. Sampling exactly from $q_c^\tau$ would require recomputing the conditionals after every reveal, i.e.\ $L$ model evaluations, which would cancel the cost reduction that d2-StepMerge provides. We therefore apply to order sampling the same within-segment approximation that d2-StepMerge applies to the likelihood: the positions of segment $n$ are drawn using the single model evaluation performed at the start of that segment. Sampling therefore requires no additional model evaluations, as the conditionals needed for the confidence weights \eqref{eq:confidence-measure} are already computed during policy-likelihood evaluation, at the price of drawing orders from a segment-level approximation $\tilde q_c^\tau$ of $q_c^\tau$, which coincides with $q_c^\tau$ when $N=L$.  A detailed description of the sampler, the resulting measure and a bound on the error it introduces are given in Appendix~\ref{app:segment-sampling}. We retrain both the d2-StepMerge baseline and our $\tau$-d2-StepMerge extension under a matched compute budget, the hyperparameters and further training details are given in Appendix~\ref{sec:exp_details_d2}.

\paragraph{Checkpoint selection.} Prior dLLM RL evaluations commonly report test accuracy at the best checkpoint over training \citep{wang2025spg,rojas2025gdpo,zhan2025agrpo}. Since selecting and evaluating the checkpoint on the same data can lead to optimistic estimates, we instead use held-out checkpoint selection. For each task, we randomly split the original test set into equal validation and evaluation halves, select the checkpoint that maximizes the average validation accuracy across generation lengths, and report its accuracy on the evaluation half. We use the same split across all methods, temperatures, and generation lengths, and we select the corresponding baseline method checkpoint (ESPO or d2) independently using the same procedure.

To reduce sensitivity to any particular split, we repeat this process over 200 random splits and report the mean accuracy difference relative to the corresponding baseline and the fraction of splits for which this difference is positive ($P_+$). Results under the conventional best-test-checkpoint protocol are reported in Appendix~\ref{app:best-ckpt}.

\subsection{Results}

\begin{table*}[h]
\centering
\scriptsize
\setlength{\tabcolsep}{1.8 pt}
\renewcommand{\arraystretch}{1.15}
\begin{tabular}{@{}l l cccc c cccc c cccc c cccc@{}}
\toprule
& & \multicolumn{4}{c}{\textbf{GSM8K}} && \multicolumn{4}{c}{\textbf{MATH}}
&& \multicolumn{4}{c}{\textbf{Countdown}} && \multicolumn{4}{c}{\textbf{Sudoku}} \\
\cmidrule(lr){3-6}\cmidrule(lr){8-11}\cmidrule(lr){13-16}\cmidrule(lr){18-21}
& $L$ & LLaDA & baseline & $\Delta$ & $P_+$ && LLaDA & baseline & $\Delta$ & $P_+$
&& LLaDA & baseline & $\Delta$ & $P_+$ && LLaDA & baseline & $\Delta$ & $P_+$ \\
\midrule
\multicolumn{21}{@{}l}{\textit{ELBO-based setting} \; } \\[1pt]
\midrule

& \textbf{128}
& 70.6 & 76.1 & \g{+0.11} & \g{0.52}
&& 28.0 & 30.2 & \rr{-0.31} & \rr{0.42}
&& 32.8 & 71.3 & \g{+8.82} & \g{0.99}
&& 24.8 & 91.7 & \rr{-0.30} & \rr{0.40} \\

& \textbf{256}
& \hl{79.0} & \hl{81.6} & \hl{\g{+0.30}} & \hl{\g{0.59}}
&& \hl{31.2} & \hl{34.5} & \hl{\g{+1.46}} & \hl{\g{0.73}}
&& \hl{19.1} & \hl{71.5} & \hl{\g{+7.58}} & \hl{\g{0.98}}
&& \hl{16.2} & \hl{83.8} & \hl{\g{+5.17}} & \hl{\g{0.96}} \\

& \textbf{512}
& 81.0 & 82.3 & \g{+0.30} & \g{0.57}
&& 34.4 & 37.5 & \g{+1.49} & \g{0.67}
&& 20.3 & 69.4 & \g{+5.18} & \g{0.84}
&& 6.1 & 75.4 & \g{+6.60} & \g{0.97} \\
\addlinespace[2pt]
\midrule
\multicolumn{21}{@{}l}{\textit{Trajectory-based setting} \; } \\[1pt]
\midrule

& \textbf{128} & 68.7 & 72.4 & \g{+1.8} & \g{0.89} && 27.8 & 28.3 & \g{+1.8} & \g{0.76}
&& \hl{18.4} & \hl{51.2} & \hl{\g{+9.3}} & \hl{\g{0.99}}
&& \hl{11.5} & \hl{90.6} & \hl{\rr{-0.5}} & \hl{\rr{0.36}} \\
& \textbf{256} & \hl{75.2} & \hl{80.8} & \hl{\g{+1.2}} & \hl{\g{0.87}}
&& 33.0 & 35.5 & \g{+0.7} & \g{0.64}
&& 19.9 & 41.3 & \g{+11.5} & \g{0.99} && 6.9 & 62.4 & \g{+1.3} & \g{0.68} \\
& \textbf{512} & 78.5 & 81.4 & \g{+2.7} & \g{0.97}
&& \hl{36.8} & \hl{38.5} & \hl{\g{+1.6}} & \hl{\g{0.70}}
&& 16.8 & 39.5 & \g{+9.4} & \g{0.98} && 5.8 & 35.7 & \g{+15.0} & \g{1.00} \\

\bottomrule
\end{tabular}
\caption{Average improvement on test accuracy (\%) across generation lengths $L$. For each setting we report the base LLaDA model and the corresponding baseline (ESPO for ELBO-based and d2-StepMerge for trajectory-based), together with the improvement $\Delta$ of our method and the probability $P_+$ that it outperforms the baseline across different validation splits used for selection. Green marks $\Delta>0$, red $\Delta<0$; shaded cells are the generation length used during training.}
\label{tab:main}
\end{table*}

\paragraph{Performance at the training length.}
Table~\ref{tab:main} shows that, at the generation length used during training (shaded cells), our method improves over the corresponding baseline in seven of the eight settings. In the \ac{ELBO}-based setting, the gains are largest on Countdown ($+7.58$, $P_+=0.98$) and Sudoku ($+5.17$, $P_+=0.96$), while MATH improves by $+1.46$ ($P_+=0.73$) and GSM8K by $+0.30$ ($P_+=0.59$). In the trajectory-based setting, we observe gains on GSM8K ($+1.2$, $P_+=0.87$), MATH ($+1.6$, $P_+=0.70$), and Countdown ($+9.3$, $P_+=0.99$), while Sudoku shows a small decrease of $-0.5$ ($P_+=0.36$). LLaDA results are obtained under each settings own evaluation code which explain differences across settings.

\paragraph{Generalization across generation lengths.}
Table~\ref{tab:main} also shows that the gains largely transfer to generation lengths not seen during training. In the \ac{ELBO}-based setting, our method improves over ESPO in six of the eight unseen-length evaluations, with only small decreases on MATH and Sudoku at $L=128$. In the trajectory-based setting, it improves over d2-StepMerge at every unseen generation length, including substantial gains on Countdown and Sudoku. These results suggest that the benefit of the confidence-based measure is not tied to the sequence length used during training.

\begin{figure*}[h!]
    \centering

    \begin{minipage}{0.24\textwidth}
        \centering
        \includegraphics[width=\linewidth]{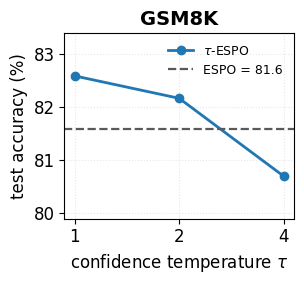}
    \end{minipage}
    \begin{minipage}{0.24\textwidth}
        \centering
        \includegraphics[width=\linewidth]{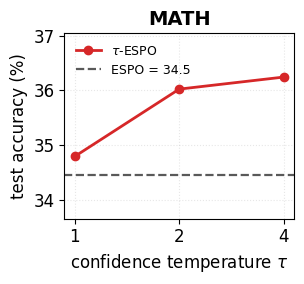}
    \end{minipage}
    \begin{minipage}{0.24\textwidth}
        \centering
        \includegraphics[width=\linewidth]{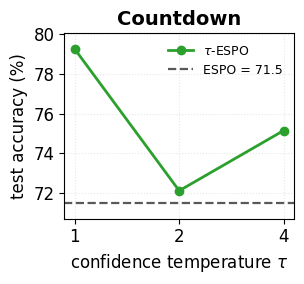}
    \end{minipage}
    \begin{minipage}{0.24\textwidth}
        \centering
        \includegraphics[width=\linewidth]{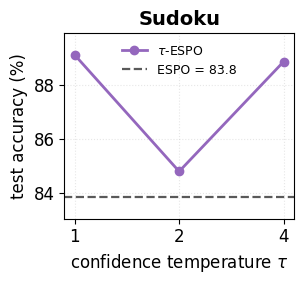}
    \end{minipage}

    \vspace{0.5em}

    \begin{minipage}{0.24\textwidth}
        \centering
        \includegraphics[width=\linewidth]{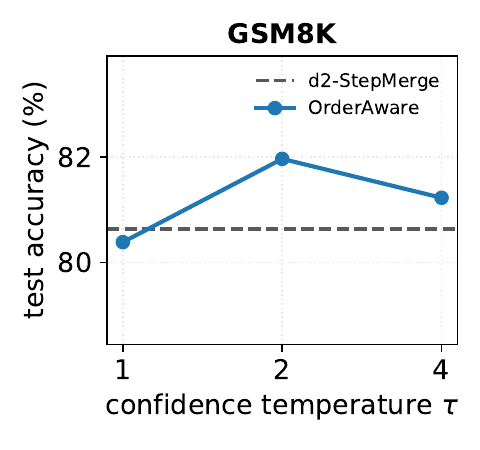}
    \end{minipage}
    \begin{minipage}{0.24\textwidth}
        \centering
        \includegraphics[width=\linewidth]{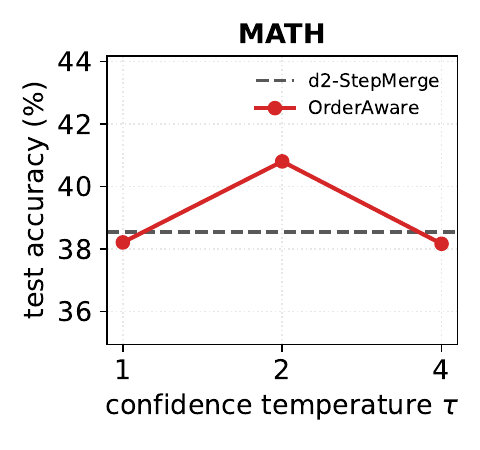}
    \end{minipage}
    \begin{minipage}{0.24\textwidth}
        \centering
        \includegraphics[width=\linewidth]{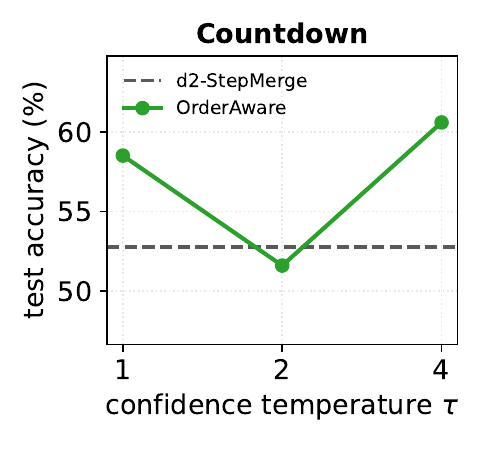}
    \end{minipage}
    \begin{minipage}{0.24\textwidth}
        \centering
        \includegraphics[width=\linewidth]{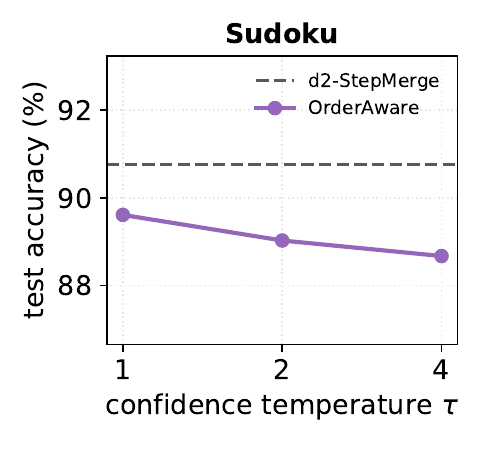}
    \end{minipage}

    \caption{
        Effect of the confidence temperature $\tau$ on test accuracy. The top row shows $\tau$-ESPO in the ELBO-based setting, while the bottom row shows $\tau$-d2Step-Merge in the trajectory-based setting. Dashed lines denote the corresponding baselines. Generation lengths are the same as used during training.
    }
    \label{fig:tau-ablation}
\end{figure*}

\paragraph{Effect of the temperature.}
We next study the effect of the confidence temperature $\tau$. Recall that the ESS diagnostic preselected $\tau\in\{1,2,4\}$ before RL. Figure~\ref{fig:tau-ablation} reports the performance of $\tau$-ESPO and $\tau$-d2 across these temperatures under our held-out checkpoint-selection protocol. The preferred temperature varies across tasks and estimator families: for example, $\tau=1$ performs best on Countdown and Sudoku for $\tau$-ESPO, while $\tau=2$ is preferred on MATH and $\tau=4$ on several trajectory-based settings. Overall, no single temperature dominates across tasks. This is consistent with the intended role of ESS as a screening heuristic rather than a direct predictor of downstream RL performance. As shown in Section~\ref{sec:measure}, higher ESS is associated with gradients that are closer to the exact likelihood gradient, whereas final RL performance also depends on task-specific effects and the dynamics of optimization throughout training. Moreover, our diagnostics are computed on the frozen base model, while the preferred measure may evolve as the policy changes. We leave adaptive or online measure selection to future work. Full numerical results are reported in Appendix~\ref{app:tau-sensitivity}.

\section{Conclusion}
In this work, we showed that the exact log-likelihood gradient and the surrogates commonly used for \ac{RL} in \acp{dLLM} admit a common form, differing in the measure over reveal orders under which per-order gradients are averaged. Building on this view, we introduced a one-parameter family of confidence-based measures that interpolates between the uniform measure of \ac{ELBO}-based methods and the concentrated measure used by trajectory-based methods. Because the choice of measure is separate from the choice of estimator,  our approach can be incorporated into both families without additional model evaluations. Across mathematical reasoning and planning tasks, confidence-based measures improve both \ac{ELBO}-based and trajectory-based baselines in most settings under matched compute.

As a natural extension, our approach allows trajectory-based methods, which typically rely on a single realized reveal order, to sample multiple orders per generation and thereby reduce estimator variance. Beyond post-training, our measure could also be incorporated into the standard \ac{ELBO} objective during pre-training. We leave both directions to future work.

\bibliographystyle{plainnat}
\bibliography{bibliography}

\appendix

\section{AI use Statement}
In this work, we use generative AI tools to provide feedback on experiments, implement methods, support qualitative data analysis, and assist in the writing of proofs. We have not used AI tools to interpret results, generate synthetic datasets, assist with translation, clean and reformat datasets, and perform other required-disclosure tasks that are not applicable to this work. We have reviewed all AI-assisted work. We take responsibility for the final content of this work, including text, claims, and artifacts produced with the aid of generative AI.

\section{Proofs}\label{app:proofs}

Throughout this section, $x$ and $y$ are fixed, and we write
\[
v_\sigma \eqdef \nabla_\theta \log \pi_\theta^\sigma(y\mid x)
\]
for the gradient associated with reveal order $\sigma$.

\subsection{Posterior gradient}

\paragraph{Proposition~\ref{prop:posterior-gradient} (Posterior gradient).}
Denote
$
q_\theta(\sigma\mid y,x) \eqdef \frac{\pi_\theta^\sigma(y\mid x)}{\sum_{\sigma'\in S_L}\pi_\theta^{\sigma'}(y\mid x)}.
$
The gradient of the order-agnostic log-likelihood \eqref{eq:true_likelihood} satisfies
\[
\nabla_\theta\log\pi_\theta(y\mid x) = \E_{\sigma\sim q_\theta(\,\cdot\,\mid y,x)} \left[ \nabla_\theta\log\pi_\theta^\sigma(y\mid x) \right].
\]

\emph{Proof.}
The result is a direct application of Fisher's identity to the finite mixture over reveal orders. The sequence likelihood is the uniform mixture of the per-order likelihoods,
\[
\pi_\theta(y\mid x)
=
\frac{1}{L!}\sum_{\sigma\in S_L}\pi_\theta^\sigma(y\mid x).
\]
Differentiating its logarithm gives
\begin{align*}
\nabla_\theta\log\pi_\theta(y\mid x)
&=
\frac{\frac{1}{L!}\sum_{\sigma}\nabla_\theta\pi_\theta^\sigma(y\mid x)}
{\pi_\theta(y\mid x)}\\
&=
\sum_{\sigma}
\frac{\pi_\theta^\sigma(y\mid x)}
{L!\,\pi_\theta(y\mid x)}
\nabla_\theta\log\pi_\theta^\sigma(y\mid x).
\end{align*}
By \eqref{eq:true_likelihood},
\[
L!\,\pi_\theta(y\mid x)
=
\sum_{\sigma'}\pi_\theta^{\sigma'}(y\mid x),
\]
so the coefficient multiplying each per-order gradient is precisely $q_\theta(\sigma\mid y,x)$. Hence
\[
\nabla_\theta\log\pi_\theta(y\mid x)
=
\E_{\sigma\sim q_\theta(\,\cdot\,\mid y,x)}[v_\sigma],
\]
which is \eqref{eq:true}. \hfill$\square$

\subsection{Gap of a measure}
\paragraph{Proposition~\ref{thm:gap} (Gap of a measure).}
For every $\nu$ with full support,
\[
\big\|g_\nu-\nabla_\theta\log\pi_\theta(y)\big\| \le \sqrt{\chi^2(q_\theta\|\nu)}\;\,s_\nu, 
\qquad s_\nu^2 \eqdef \E_{\sigma\sim\nu} \big\|\nabla_\theta\log\pi_\theta^\sigma(y)-g_\nu\big\|^2.
\]

\emph{Proof.}
Let
$
r(\sigma)\eqdef \frac{q_\theta(\sigma\mid y,x)}{\nu(\sigma)}.
$
Because $\nu$ has full support, $r$ is well defined. Moreover, $r$ is an importance ratio from $\nu$ to the posterior, so
\[
\E_\nu[r]=1
\qquad\text{and}\qquad
\E_\nu[r\,v_\sigma]=\E_{q_\theta}[v_\sigma]= \nabla_\theta\log\pi_\theta(y\mid x).
\]
Hence the difference between the exact gradient and $g_\nu=\E_\nu[v_\sigma]$ can be written as
\[
\nabla_\theta\log\pi_\theta(y\mid x)-g_\nu
= \E_\nu[r\,v_\sigma] - \E_\nu[v_\sigma]
= \E_\nu[(r-1)v_\sigma].
\]
Since $\E_\nu[r-1]=0$, subtracting the constant vector $g_\nu$ inside the expectation does not change its value. Therefore,
\[
\nabla_\theta\log\pi_\theta(y\mid x)-g_\nu
=
\E_\nu\!\left[(r-1)(v_\sigma-g_\nu)\right].
\]
This expression makes the two sources of discrepancy explicit: how much the measure $\nu$ differs from the posterior, through $r-1$, and how much the per-order gradient varies under $\nu$, through $v_\sigma-g_\nu$. Applying Cauchy--Schwarz gives
\[
\big\|\nabla_\theta\log\pi_\theta(y\mid x)-g_\nu\big\|
\le
\sqrt{\E_\nu[(r-1)^2]}\,
\sqrt{\E_\nu\!\left[\|v_\sigma-g_\nu\|^2\right]}
=
\sqrt{\chi^2(q_\theta\|\nu)}\,s_\nu.
\]
The first factor is exactly the Pearson $\chi^2$ divergence between $q_\theta$ and $\nu$, while the second is the gradient dispersion $s_\nu$ defined in \eqref{eq:bound}. This proves the result. \hfill$\square$

\subsection{Comparing the confidence measure with the uniform measure}
\label{app:confidence}

The exact posterior probability of revealing position $i$ next depends on both the probability of its realized token and the summed likelihood of all continuations after revealing it, whereas the confidence measure \eqref{eq:confidence-measure} uses the current token probability alone. This section characterizes exactly when it improves on the uniform measure, for a fixed model, prompt, and response.

\paragraph{Setting.}
As in the rest of this appendix, $x$ and $y$ are fixed, and all quantities are computed from the model's predictions on this response. We use the per-order likelihood $\pi_\theta^\sigma(y\mid x)$ of \eqref{eq:order_likelihood}, the order posterior $q_\theta(\sigma)\eqdef q_\theta(\sigma\mid y,x)$ of Proposition~\ref{prop:posterior-gradient}, the uniform measure $U\eqdef\Unif(S_L)$ of \eqref{eq:elbo_orders}, and the confidence measure $q_c^\tau$ of \eqref{eq:confidence-measure}--\eqref{eq:order-sampling}. In addition,
\begin{itemize}[leftmargin=2em]
    \item $\beta\eqdef1/\tau$ denotes the inverse temperature of \eqref{eq:confidence-measure}, with $\beta=0$ ($\tau=\infty$) giving $q_c^\tau=U$;
    \item $M_t(\sigma)$ is the set of positions still masked before step $t$, i.e.\ the positions $i$ with $m_{\sigma_{<t},i}=1$, so that $|M_t(\sigma)|=L-t+1$, and we abbreviate the conditionals of \eqref{eq:order_likelihood} as $p_{t,j}\eqdef p_\theta(y_j\mid y_{\sigma_{<t}},x)$, the confidence of the model in the realized token at position $j\in M_t(\sigma)$; since $p_\theta$ is a softmax output, $\log p_{t,j}$ is finite;
    \item the \emph{confidence advantage} of an order is
    \begin{equation}\label{eq:confidence-advantage}
    \Delta(\sigma)\eqdef\sum_{t=1}^{L}\Big[\log p_{t,\sigma_t}-\frac{1}{L-t+1}\sum_{j\in M_t(\sigma)}\log p_{t,j}\Big],
    \end{equation}
    which, at each step, compares the log-confidence of the token that $\sigma$ reveals with the average log-confidence of all tokens still masked. It is positive when $\sigma$ tends to reveal confident tokens first.
\end{itemize}
All sums over $\sigma$ are finite sums over the $L!$ orders, so derivatives in $\beta$ may be taken term by term.

\begin{theorem}[Confidence measure versus uniform measure]\label{thm:confidence}
Let $D_{\KL}(\beta)\eqdef\KL(q_\theta\|q_c^\tau)$ and $D_{\chi^2}(\beta)\eqdef\chi^2(q_\theta\|q_c^\tau)$, and let $\tilde q(\sigma)\propto q_\theta(\sigma)^2$.
\begin{enumerate}[leftmargin=2em]
    \item $D_{\KL}$ and $D_{\chi^2}$ are convex functions of $\beta$.
    \item Their slopes at the uniform measure are
    \[
    D_{\KL}'(0)=-\,\E_{\sigma\sim q_\theta}[\Delta(\sigma)],
    \qquad
    D_{\chi^2}'(0)=-\big(1+\chi^2(q_\theta\|U)\big)\,\E_{\sigma\sim\tilde q}[\Delta(\sigma)].
    \]
    \item Consequently, some finite temperature gives a measure strictly closer to the posterior than the uniform measure in $\KL$ if and only if $\E_{q_\theta}[\Delta]>0$. If $\E_{q_\theta}[\Delta]\le0$, the uniform measure is at least as close as every confidence measure. The same holds for $\chi^2$ with $\E_{\tilde q}[\Delta]$ in place of $\E_{q_\theta}[\Delta]$.
\end{enumerate}
\end{theorem}

\paragraph{Interpretation.}
\begin{itemize}[leftmargin=2em]
    \item \emph{Confidence advantage $\Delta(\sigma)$.} As noted above, it compares at each step the log-confidence of the token that $\sigma$ reveals with the average log-confidence of all tokens still masked. For uniformly random orders it averages to zero, $\E_{\sigma\sim U}[\Delta(\sigma)]=0$: given the positions revealed before step $t$, a uniformly chosen masked position has, on average, the average log-confidence, so every bracket in \eqref{eq:confidence-advantage} has zero mean. The conditions of Theorem~\ref{thm:confidence} therefore compare the posterior against this baseline.
    \item \emph{The condition $\E_{q_\theta}[\Delta]>0$.} It asks whether the orders that the model finds likely reveal confident tokens first more often than random orders do, i.e.\ whether the posterior departs from the uniform measure in the direction of confidence. If it does, tilting the measure towards confident tokens moves it towards the posterior. If it does not, tilting cannot bring it closer. The weights $\tilde q\propto q_\theta^2$ ask the same question with more emphasis on the most likely orders.
    \item \emph{$\chi^2$.} The $\chi^2$ version matters because Proposition~\ref{thm:gap} bounds the gradient error of a measure by $\chi^2(q_\theta\|\nu)$, and because, by Proposition~\ref{prop:ess}, it is the quantity the ESS of Section~\ref{sec:measure} estimates; convexity of $D_{\chi^2}$ in $\beta$ then makes every local maximum of the asymptotic within-block ESS over $\tau$ a global one.
    \item \emph{Relation to the measurements of Section~\ref{sec:experiments}.} The theorem is the theoretical counterpart of Figure~\ref{fig:tau-grad}, which shows that the confidence-based gradient estimator is closer to the reference than its uniform counterpart, i.e.\ that the condition appears to hold on the models and tasks we study.
\end{itemize}

\emph{Proof.}

\textbf{Part 1: the log-probability of an order is convex in $\beta$.}
By \eqref{eq:order-sampling}, the confidence measure builds an order one position at a time, so the probability of an order is the product of the probabilities of its steps:
\[
q_c^\tau(\sigma)
=\prod_{t=1}^{L}q_{c,\sigma_t}^\tau\big(m_{\sigma_{<t}}\big)
=\prod_{t=1}^{L}\frac{p_{t,\sigma_t}^{\,\beta}}{\sum_{k\in M_t(\sigma)}p_{t,k}^{\,\beta}}>0 .
\]
Taking logarithms, $\ell_\sigma(\beta)\eqdef-\log q_c^\tau(\sigma)$ reads
\[
\ell_\sigma(\beta)=\sum_{t=1}^{L}\left[\log\sum_{k\in M_t(\sigma)}p_{t,k}^{\,\beta}-\beta\log p_{t,\sigma_t}\right].
\]
Since $\frac{d}{d\beta}p^\beta=p^\beta\log p$, the derivative of the first term is $\frac{d}{d\beta}\log\sum_k p_{t,k}^{\,\beta}=\frac{\sum_j p_{t,j}^{\,\beta}\log p_{t,j}}{\sum_k p_{t,k}^{\,\beta}}$, and the derivative of the second term is $\log p_{t,\sigma_t}$. Hence
\begin{equation}\label{eq:ell-first-derivative}
\ell_\sigma'(\beta)=\sum_{t=1}^{L}\Bigg[\frac{\sum_{j\in M_t(\sigma)}p_{t,j}^{\,\beta}\log p_{t,j}}{\sum_{k\in M_t(\sigma)}p_{t,k}^{\,\beta}}-\log p_{t,\sigma_t}\Bigg].
\end{equation}
At $\beta=0$, every $p_{t,j}^{\,\beta}$ equals $1$, and there are $L-t+1$ masked positions at step $t$. The fraction becomes the plain average of $\log p_{t,j}$ over the masked positions, so, comparing with \eqref{eq:confidence-advantage},
\begin{equation}\label{eq:ell-slope-zero}
\ell_\sigma'(0)=-\Delta(\sigma).
\end{equation}
Also at $\beta=0$, each step chooses uniformly among the masked positions, so $q_c^\tau(\sigma)=\prod_{t=1}^{L}\frac{1}{L-t+1}=\frac{1}{L!}$, i.e.\ $q_c^\tau=U$ and $\ell_\sigma(0)=\log L!$.

The term $\log p_{t,\sigma_t}$ in \eqref{eq:ell-first-derivative} does not depend on $\beta$, so only the fraction has to be differentiated. Applying the quotient rule to it, and again $\frac{d}{d\beta}p^\beta=p^\beta\log p$,
\[
\ell_\sigma''(\beta)
=\sum_{t=1}^{L}\Bigg[
\frac{\sum_{j\in M_t(\sigma)}p_{t,j}^{\,\beta}\,(\log p_{t,j})^2}{\sum_{k\in M_t(\sigma)}p_{t,k}^{\,\beta}}
-\Bigg(\frac{\sum_{j\in M_t(\sigma)}p_{t,j}^{\,\beta}\log p_{t,j}}{\sum_{k\in M_t(\sigma)}p_{t,k}^{\,\beta}}\Bigg)^{\!2}
\;\Bigg].
\]
Each bracket is the variance of the log-confidence of the positions still masked when one of them is drawn with probabilities $p_{t,j}^{\,\beta}/\sum_{k\in M_t(\sigma)}p_{t,k}^{\,\beta}$, that is, drawn from the confidence measure at step $t$. Therefore $\ell_\sigma''(\beta)\ge0$, and $\ell_\sigma$ is convex in $\beta$ for every order $\sigma$.

\textbf{Part 2: both divergences are convex, with the stated slopes at $\beta=0$.}
By definition,
\[
D_{\KL}(\beta)=\sum_\sigma q_\theta(\sigma)\log\frac{q_\theta(\sigma)}{q_c^\tau(\sigma)}=\sum_\sigma q_\theta(\sigma)\log q_\theta(\sigma)+\sum_\sigma q_\theta(\sigma)\,\ell_\sigma(\beta).
\]
The first sum does not depend on $\beta$. The second is a sum of convex functions with non-negative weights $q_\theta(\sigma)$, so $D_{\KL}$ is convex. Its derivative is $D_{\KL}'(\beta)=\sum_\sigma q_\theta(\sigma)\,\ell_\sigma'(\beta)$, so, by \eqref{eq:ell-slope-zero},
\begin{equation}\label{eq:kl-slope-zero}
D_{\KL}'(0)=-\sum_\sigma q_\theta(\sigma)\,\Delta(\sigma)=-\,\E_{\sigma\sim q_\theta}[\Delta(\sigma)].
\end{equation}
Similarly, by definition,
\[
1+D_{\chi^2}(\beta)=\sum_\sigma\frac{q_\theta(\sigma)^2}{q_c^\tau(\sigma)}=\sum_\sigma q_\theta(\sigma)^2\,e^{\ell_\sigma(\beta)}.
\]
For each $\sigma$, $\frac{d^2}{d\beta^2}e^{\ell_\sigma(\beta)}=e^{\ell_\sigma(\beta)}\big(\ell_\sigma''(\beta)+\ell_\sigma'(\beta)^2\big)\ge0$ since $\ell_\sigma''\ge0$, so $e^{\ell_\sigma}$ is convex, and so is $D_{\chi^2}$ as a sum of convex functions with non-negative weights $q_\theta(\sigma)^2$. Its derivative at $\beta=0$ is, using $e^{\ell_\sigma(0)}=L!$ and \eqref{eq:ell-slope-zero},
\[
D_{\chi^2}'(0)=\sum_\sigma q_\theta(\sigma)^2\,e^{\ell_\sigma(0)}\,\ell_\sigma'(0)=-L!\sum_\sigma q_\theta(\sigma)^2\,\Delta(\sigma).
\]
Since $L!\sum_\sigma q_\theta(\sigma)^2=\sum_\sigma q_\theta(\sigma)^2/U(\sigma)=1+\chi^2(q_\theta\|U)$, and $\tilde q(\sigma)=q_\theta(\sigma)^2/\sum_{\sigma'}q_\theta(\sigma')^2$, this equals
\begin{equation}\label{eq:chi2-slope-zero}
D_{\chi^2}'(0)=-\big(1+\chi^2(q_\theta\|U)\big)\,\E_{\sigma\sim\tilde q}[\Delta(\sigma)].
\end{equation}
This proves items 1 and 2.

\textbf{Part 3: comparison with the uniform measure.}
Let $D$ be either $D_{\KL}$ or $D_{\chi^2}$, which by Part 2 is convex, with $D(0)$ the divergence between the posterior and the uniform measure. A convex function lies above its tangent line at $\beta=0$:
\[
D(\beta)\ge D(0)+\beta\,D'(0)\qquad\text{for all }\beta\ge0 .
\]
If $D'(0)\ge0$, this gives $D(\beta)\ge D(0)$ for every $\beta$: no confidence measure is closer to the posterior than the uniform measure. If $D'(0)<0$, then by definition of the derivative, $D(\beta)<D(0)$ for all small enough $\beta>0$: some finite temperature is strictly closer to the posterior than the uniform measure. By \eqref{eq:kl-slope-zero} and \eqref{eq:chi2-slope-zero}, $D'(0)<0$ exactly when $\E_{q_\theta}[\Delta]>0$ for $\KL$, and when $\E_{\tilde q}[\Delta]>0$ for $\chi^2$, which proves item 3. Finally, a convex function has no local minimum other than its global minima.
\hfill$\blacksquare$

\subsection{Effective sample size}
\paragraph{Proposition~\ref{prop:ess} (Effective sample size).}
Let $\sigma_1,\ldots,\sigma_K\sim\nu$ and define the self-normalized importance weights
\[
w_k
=
\frac{\pi_\theta^{\sigma_k}(y)/\nu(\sigma_k)}
{\sum_{j=1}^K \pi_\theta^{\sigma_j}(y)/\nu(\sigma_j)}.
\]
With $\Neff=(\sum_k w_k)^2/\sum_k w_k^2$,
\[
\Neff/K
\xrightarrow{\ K\to\infty\ }
\frac{1}{1+\chi^2(q_\theta\|\nu)}.
\]

\emph{Proof.}
It is convenient to work first with the unnormalized importance ratio
\[
r(\sigma)\eqdef\frac{q_\theta(\sigma\mid y,x)}{\nu(\sigma)}.
\]
The unknown normalizing constant in $q_\theta$ is common to all samples and therefore disappears after self-normalization, so the weights obtained from $r(\sigma_k)$ are identical to those obtained from $\pi_\theta^{\sigma_k}(y)/\nu(\sigma_k)$.

Writing $r_k=r(\sigma_k)$, the effective sample size can therefore be expressed as
\[
\frac{\Neff}{K} = \frac{\left(\frac{1}{K}\sum_{k=1}^K r_k\right)^2}
{\frac{1}{K}\sum_{k=1}^K r_k^2}.
\]
Because $\sigma_k$ are i.i.d.\ under $\nu$, the law of large numbers gives
\[
\frac{1}{K}\sum_{k=1}^K r_k
\longrightarrow
\E_\nu[r]
=
1,
\]
and
\[
\frac{1}{K}\sum_{k=1}^K r_k^2
\longrightarrow
\E_\nu[r^2].
\]
Finally,
\[
\E_\nu[r^2]
=
\sum_\sigma \nu(\sigma)
\left(\frac{q_\theta(\sigma\mid y,x)}{\nu(\sigma)}\right)^2
=
1+\chi^2(q_\theta\|\nu).
\]
Combining the two limits yields
\[
\frac{\Neff}{K}
\longrightarrow
\frac{1}{1+\chi^2(q_\theta\|\nu)},
\]
as claimed. \hfill$\square$

\subsection{Block diffusion models.}\label{app:block-ess}
Deployed samplers typically decode semi-autoregressively: the response is partitioned into $B$ blocks that are generated left to right, while the reveal order remains free within each block. Writing $\sigma=(\sigma_1,\ldots,\sigma_B)$ as a collection of within-block reveal orders, the order posterior factorizes as
$
q_\theta(\sigma\mid y,x) = \prod_{b=1}^B q_{\theta,b}(\sigma_b\mid y_{<b},x).
$
For a measure $\nu$ with the corresponding semi-autoregressive factorization, the $\chi^2$ divergence therefore satisfies
\begin{equation*}
1+\chi^2(q_\theta\|\nu) = \prod_{b=1}^B \left( 1+\chi^2(q_{\theta,b}\|\nu_b) \right),
\end{equation*}
Hence, the sequence-level ESS decays multiplicatively across blocks. Even moderate per-block mismatch can therefore make the full-sequence ESS prohibitively small to estimate. We instead evaluate ESS within each block, matching the granularity at which the sampler makes ordering decisions.

\subsection{Practical $\tau$-ESPO as a reveal-event measure}
\label{app:tau_espo_event}

Equation~\eqref{eq:marginalized-gradient} characterizes the gradient obtained when intermediate mask states are sampled from the distribution induced by the confidence-based order measure $q_c^\tau$. In practical $\tau$-ESPO, however, we retain the mask-state sampling procedure of ESPO and apply $q_c^\tau$ only to weight the masked positions conditionally on the sampled mask. This preserves the single-forward-pass structure of ESPO, but the resulting update is not, in general, equal to $g_{q_c^\tau}$. We show that it nevertheless admits an exact interpretation as an expectation over local reveal events.

For a mask $m$ and masked position $i$, define
\[
v_\theta(m,i)\eqdef\nabla_\theta\log p_\theta(y_i\mid y_m,x),
\]
and let a reveal event be $z=(\ell,m,i)$, where $\ell$ positions remain masked, $m\in\mathcal M_\ell$, and $m_i=1$. The exact posterior over reveal orders induces the event distribution
\[
d_\star(\ell,m,i)\eqdef\frac{1}{L}\Pr_{\sigma\sim q_\theta(\,\cdot\,\mid y,x)}\!\left(m_\ell(\sigma)=m,\;\sigma(L-\ell+1)=i\right).
\]
By construction, sampling $z\sim d_\star$ is equivalent to sampling an order $\sigma\sim q_\theta$ and then selecting one of its $L$ reveal steps uniformly. Therefore,
\[
L\,\E_{z\sim d_\star}[v_\theta(z)]
=
\E_{\sigma\sim q_\theta}
\left[
\sum_{t=1}^L
\nabla_\theta\log p_\theta(y_{\sigma(t)}\mid y_{\sigma(<t)},x)
\right]
=
\nabla_\theta\log\pi_\theta(y\mid x),
\]
where the last equality follows from Proposition~\ref{prop:posterior-gradient}.

Now let $\mu_\ell(m)$ denote the marginal distribution over masks used by the ESPO estimator when $\ell$ positions are masked. Practical $\tau$-ESPO has expected update
\[
\widetilde g_\tau
=
L\,\E_{\ell\sim\Unif\{1,\ldots,L\}}\E_{m\sim\mu_\ell}
\left[
\sum_{i=1}^L m_i q_{c,i}^\tau(m)v_\theta(m,i)
\right].
\]
Defining
\[
d_\tau^{\mathrm{ESPO}}(\ell,m,i)
\eqdef
\frac{1}{L}\mu_\ell(m)m_iq_{c,i}^\tau(m),
\]
gives the exact representation
\[
\widetilde g_\tau
=
L\,\E_{z\sim d_\tau^{\mathrm{ESPO}}}[v_\theta(z)].
\]
Thus, practical $\tau$-ESPO does not generally correspond to the full reveal-order measure $q_c^\tau$, but it does correspond exactly to a well-defined distribution over reveal events.

The argument of Proposition~\ref{thm:gap} applies directly on this event space. For any event distribution $d$ whose support contains that of $d_\star$,
\[
\left\|L\E_d[v_\theta(z)]-\nabla_\theta\log\pi_\theta(y\mid x)\right\|
\le
L\sqrt{\chi^2(d_\star\|d)}\,s_d,
\]
where
\[
s_d^2\eqdef\E_d\left\|v_\theta(z)-\E_d[v_\theta(z)]\right\|^2.
\]
In particular, the bound applies to $d=d_\tau^{\mathrm{ESPO}}$.

Finally, writing
\[
d_\star(\ell,m,i)=\frac{1}{L}\rho_{\star,\ell}(m)q_\star(i\mid m),
\qquad
d_\tau^{\mathrm{ESPO}}(\ell,m,i)=\frac{1}{L}\mu_\ell(m)q_c^\tau(i\mid m),
\]
makes the approximation explicit. Practical $\tau$-ESPO differs from the exact posterior event measure through both the mask-state distribution, $\rho_{\star,\ell}$ versus $\mu_\ell$, and the conditional reveal distribution, $q_\star(\,\cdot\,\mid m)$ versus $q_c^\tau(\,\cdot\,\mid m)$. Retaining $\mu_\ell$ preserves the computational efficiency of ESPO, while confidence weighting modifies only the conditional distribution over which masked positions contribute to the update.

For completeness, the same argument also quantifies the gap between practical $\tau$-ESPO and the ideal gradient $g_{q_c^\tau}$. Let $\rho_{\tau,\ell}(m)$ denote the mask-state distribution induced by sequentially sampling from $q_c^\tau$, and define
\[
d_\tau^\star(\ell,m,i)
\eqdef
\frac{1}{L}\rho_{\tau,\ell}(m)q_c^\tau(i\mid m).
\]
Then $g_{q_c^\tau}=L\,\E_{z\sim d_\tau^\star}[v_\theta(z)]$, while practical $\tau$-ESPO uses $d_\tau^{\mathrm{ESPO}}$. Hence,
\[
\left\|\widetilde g_\tau-g_{q_c^\tau}\right\|
\le
L\sqrt{\chi^2(d_\tau^\star\|d_\tau^{\mathrm{ESPO}})}\,s_{d_\tau^{\mathrm{ESPO}}}.
\]
Because the two measures share the same conditional reveal distribution $q_c^\tau(i\mid m)$, this gap isolates the effect of retaining the ESPO mask-state distribution instead of sampling masks from the occupancy induced by $q_c^\tau$.

\subsection{Segment-level order sampling in $\tau$-d2-StepMerge}
\label{app:segment-sampling}

In $\tau$-d2-StepMerge (Section~\ref{subsec:exp_setup}), the $L$ reveal steps are split into $N$ segments of $S=L/N$ steps, and all positions revealed in a segment are scored by a single model evaluation on the state at the start of that segment, as in d2-StepMerge \citep{wang2026d}. We use the same evaluation to sample the positions of the segment, so that order sampling adds no model evaluations. This section states the implemented sampler, defines the resulting measure $\tilde q_c^\tau$, and bounds its deviation from the confidence-based measure $q_c^\tau$ of \eqref{eq:confidence-measure}.

\paragraph{Notation.}
We keep the notation of \eqref{eq:confidence-measure}--\eqref{eq:order-sampling} and \eqref{eq:d2stepmerge}: $m_{\sigma_{<t}}$ is the mask before step $t$, that is, with $\sigma_1,\dots,\sigma_{t-1}$ revealed, step $t$ belongs to segment $n(t)=\lceil t/S\rceil$, and $S=L/N$. We abbreviate $p_j(m)\eqdef p_\theta(y_j\mid y_m,x)$ and write $M(m)\eqdef\{j:m_j=1\}$ for the set of masked positions of $m$. The state on which segment $n$ is evaluated in \eqref{eq:d2stepmerge} is the one at its first step, $(n-1)S+1$, and we denote its mask by
\[
    m^{(n)}\eqdef m_{\sigma_{<(n-1)S+1}},
\]
so that $y_{m^{(n)}}$ is the response with all tokens of segments $1,\dots,n-1$ revealed and those of segments $n,\dots,N$ still masked. In particular $m^{(n(t))}=m_{\sigma_{<t}}$ exactly at the first step of each segment, and there are $N$ such steps.

\paragraph{Implemented procedure.}
For segment $n$, one forward pass on $y_{m^{(n)}}$ returns $p_j(m^{(n)})$ for every masked position $j$. The $S$ positions of the segment are then drawn sequentially without replacement: at step $t$, position $\sigma_t$ is drawn with probability proportional to $p_j(m^{(n)})^{1/\tau}$, renormalized over the positions of $M(m_{\sigma_{<t}})$ that are still masked, and are scored with that same pass in \eqref{eq:d2stepmerge}. The only difference from \eqref{eq:confidence-measure}--\eqref{eq:order-sampling} is that the conditionals are not updated within a segment.

\paragraph{The two measures.}
The confidence-based measure recomputes the conditionals after every reveal,
\begin{equation}\label{eq:qc-product}
    q_c^\tau(\sigma)=\prod_{t=1}^{L}\frac{p_{\sigma_t}(m_{\sigma_{<t}})^{1/\tau}}{\sum_{j\in M(m_{\sigma_{<t}})}p_j(m_{\sigma_{<t}})^{1/\tau}},
\end{equation}
whereas the sampler above assigns to $\sigma$ the probability
\begin{equation}\label{eq:qct-product}
    \tilde q_c^\tau(\sigma)=\prod_{t=1}^{L}\frac{p_{\sigma_t}(m^{(n(t))})^{1/\tau}}{\sum_{j\in M(m_{\sigma_{<t}})}p_j(m^{(n(t))})^{1/\tau}}.
\end{equation}
The two expressions differ only in the mask at which the conditionals are evaluated: the current mask $m_{\sigma_{<t}}$ for $q_c^\tau$, and the segment-start mask $m^{(n(t))}$ for $\tilde q_c^\tau$. Both normalizers sum over the same set $M(m_{\sigma_{<t}})$, because the draws are made without replacement and renormalized over the remaining positions. For block diffusion models, $M(m_{\sigma_{<t}})$ is restricted to the masked positions of the current block and nothing below changes.

\paragraph{Within-segment drift.}
We quantify the gap through the amount by which the conditionals move inside a segment. Assume there is $\varepsilon\ge0$ such that, for every order $\sigma$, every step $t$ and every $j\in M(m_{\sigma_{<t}})$,
\begin{equation}\label{eq:drift}
    \big|\log p_j(m_{\sigma_{<t}})-\log p_j(m^{(n(t))})\big|\le\varepsilon .
\end{equation}
That is, revealing tokens within a segment changes the log-probability of any still-masked token by at most $\varepsilon$. This is a two-sided, token-level analogue of the quantity that controls the approximation error of the d2-StepMerge likelihood \citep[Theorem~4.1]{wang2026d}; the bound below is derived directly and does not rely on their result.

\begin{proposition}[Segment-level order sampling]\label{prop:segment-sampling}
Under \eqref{eq:drift}, for every order $\sigma$,
\begin{equation}\label{eq:segment-bound}
    \big|\log\tilde q_c^\tau(\sigma)-\log q_c^\tau(\sigma)\big|
    \le
    \frac{2(L-N)\,\varepsilon}{\tau}.
\end{equation}
In particular, $\tilde q_c^\tau=q_c^\tau$ when $\varepsilon=0$.
\end{proposition}

\emph{Proof.}
Fix an order $\sigma$. By \eqref{eq:qc-product} and \eqref{eq:qct-product}, both measures are products over the same steps $t=1,\dots,L$, and at each step they condition on the same prefix $\sigma_{<t}$, hence on the same current mask $m_{\sigma_{<t}}$ and the same candidate set $M(m_{\sigma_{<t}})$. They differ only in the weights given to the candidates. For $j\in M(m_{\sigma_{<t}})$ write
\[
    a_j\eqdef p_j(m_{\sigma_{<t}})^{1/\tau},
    \qquad
    b_j\eqdef p_j(m^{(n(t))})^{1/\tau},
\]
so that the step-$t$ factor is $a_{\sigma_t}/\sum_{j\in M(m_{\sigma_{<t}})}a_j$ for $q_c^\tau$ and $b_{\sigma_t}/\sum_{j\in M(m_{\sigma_{<t}})}b_j$ for $\tilde q_c^\tau$. Taking logarithms,
\[
    \log q_c^\tau(\sigma)-\log\tilde q_c^\tau(\sigma)=\sum_{t=1}^{L}\Delta_t,
    \qquad
    \Delta_t\eqdef\big(\log a_{\sigma_t}-\log b_{\sigma_t}\big)
    -\Big(\log\!\!\sum_{j\in M(m_{\sigma_{<t}})}\!\!a_j-\log\!\!\sum_{j\in M(m_{\sigma_{<t}})}\!\!b_j\Big).
\]
Dividing \eqref{eq:drift} by $\tau$ gives $|\log a_j-\log b_j|\le\varepsilon/\tau$ for every $j\in M(m_{\sigma_{<t}})$, or equivalently
\[
    e^{-\varepsilon/\tau}\,b_j\le a_j\le e^{\varepsilon/\tau}\,b_j .
\]
Since $\sigma_t\in M(m_{\sigma_{<t}})$, this bounds the first term of $\Delta_t$ by $\varepsilon/\tau$. Summing the same inequalities over $j\in M(m_{\sigma_{<t}})$, which is the same set for both measures, gives
\[
    e^{-\varepsilon/\tau}\!\!\sum_{j\in M(m_{\sigma_{<t}})}\!\!b_j
    \;\le\;
    \sum_{j\in M(m_{\sigma_{<t}})}\!\!a_j
    \;\le\;
    e^{\varepsilon/\tau}\!\!\sum_{j\in M(m_{\sigma_{<t}})}\!\!b_j ,
\]
so the second term of $\Delta_t$ is bounded by $\varepsilon/\tau$ as well, and $|\Delta_t|\le2\varepsilon/\tau$ by the triangle inequality. It remains to sum over steps. At the first step of each segment, $t=(n(t)-1)S+1$, so $m_{\sigma_{<t}}=m^{(n(t))}$, $a_j=b_j$ for all $j$ and $\Delta_t=0$. There are $N$ such steps, hence at most $L-N$ non-zero terms and
\[
    \big|\log q_c^\tau(\sigma)-\log\tilde q_c^\tau(\sigma)\big|
    \le\sum_{t}|\Delta_t|
    \le\frac{2(L-N)\,\varepsilon}{\tau}.
\]
If $\varepsilon=0$, every $\Delta_t$ vanishes and the two measures coincide. \hfill$\square$

\section{Experiments}
\subsection{Further implementation details}\label{sec:further_details}

\subsubsection{$\tau$-ESPO}\label{sec:exp_details_espo}
We build our method on top of the ESPO implementation and follow their training recipe unless stated otherwise.
We apply LoRA \citep{hu2022lora} with rank $r=128$ and scaling factor $\alpha=64$, and optimize with AdamW \citep{loshchilov2019decoupled} using $\beta_1=0.9$, $\beta_2=0.99$, a constant learning rate of $3\times10^{-6}$, weight decay $0.01$, and gradient clipping at $0.2$, with a KL coefficient of $\beta=10^{-2}$.
Each update uses $\mu=8$ policy updates and $M=2$ Monte Carlo samples of the \ac{ELBO}.
The per-dataset generation and optimization settings are reported in Table~\ref{tab:params_espo}.

\begin{table}[h]
\centering
\begin{tabular}{lcc@{\hskip 2em}ccc}
\toprule
& \multicolumn{2}{c@{\hskip 2em}}{Generation} & \multicolumn{3}{c}{Optimization} \\
\cmidrule(r{2em}){2-3} \cmidrule{4-6}
Dataset & $L$ & Steps & $G$ & $\mu$ & Batch size \\
\midrule
Countdown & 256 & 128 & 6  & 8 & 96  \\
Sudoku    & 256 & 128 & 6  & 8 & 96  \\
GSM8K     & 256 & 128 & 6  & 8 & 96  \\
MATH500   & 256 & 128 & 16 & 8 & 256 \\
\bottomrule
\end{tabular}
\caption{Experimental settings per dataset for $\tau$-ESPO. $L$ is the generation length and Steps the number of denoising steps, used both during training and at evaluation. For the optimization, $G$ is the number of rollouts per prompt and $\mu$ the number of policy updates per generation.}
\label{tab:params_espo}
\end{table}

\subsubsection{$\tau$-d2}\label{sec:exp_details_d2}
We build our method on top of the implementation of \citet{wang2026d}, and follow their setup unless stated otherwise.
We apply LoRA \citep{hu2022lora} with rank $r=128$, scaling factor $\alpha=64$ and dropout $0.05$, and optimize with AdamW \citep{loshchilov2019decoupled} using $\beta_1=0.9$, $\beta_2=0.99$, a constant learning rate of $3\times10^{-6}$, weight decay $0.1$, and gradient clipping at $0.2$.
The \ac{GRPO} clipping range is $\epsilon=0.5$ and the KL coefficient is $\beta=0.04$, with the reference model synchronized every $64$ steps. Generation uses semi-autoregressive decoding with a block length of $32$ and low-confidence remasking, and prompts are randomly masked with probability $0.15$ when computing the policy likelihood. 

\begin{table}[h!]
\centering
\begin{tabular}{lccc@{\hskip 2em}ccc}
\toprule
& \multicolumn{3}{c@{\hskip 2em}}{Generation} & \multicolumn{3}{c}{Optimization} \\
\cmidrule(r{2em}){2-4} \cmidrule{5-7}
Dataset & $L$ & $N$ & Steps & $G$ & $\mu$ & Batch size \\
\midrule
Countdown & 128 & 16 & 64  & 6 & 6  & 24 \\
Sudoku    & 128 & 16 & 64  & 6 & 6  & 24 \\
GSM8K     & 256 & 16 & 128 & 6 & 12 & 12 \\
MATH      & 512 & 32 & 256 & 6 & 12 & 24 \\
\bottomrule
\end{tabular}
\caption{Experimental settings per dataset for $\tau$-d2. $L$ is the generation length, $N$ the number of segments used by the estimator, and Steps the number of denoising steps, set to $L/2$. For the optimization, $G$ is the number of rollouts per prompt, $\mu$ the number of policy updates per generation, and the batch size is reported as the number of prompts per gradient update times $G$.}
\label{tab:params_d2}
\end{table}

The per-dataset generation and optimization settings are reported in Table~\ref{tab:params_d2}. The number of segments $N$ differs from the original paper for GSM8K and MATH: because sampled orders respect the block structure of the generation, choosing segments of the same size as a block would make our estimator coincide with the baseline, so we use a finer segmentation instead.
During generation the number of denoising steps is set to half the generation length, which corresponds to revealing two tokens per step. Rather than reporting the numbers of \citet{wang2026d}, we rerun their implementation ourselves, so that both methods are compared under the same training regime and compute budget.

\subsection{Sensitivity to the confidence temperature}\label{app:tau-sensitivity}

Tables~\ref{tab:tau-sensitivity-elbo} and~\ref{tab:tau-sensitivity-d2} report the full results for the fixed temperatures $\tau\in\{1,2,4\}$ underlying the temperature-sensitivity analysis in the main text. Checkpoints are selected using the held-out procedure described above. We report performance at the training generation length, together with the mean difference $\Delta$ relative to the corresponding baseline and the fraction of splits for which this difference is positive ($P_+$). The effect of $\tau$ is task dependent: several temperatures can improve over the baseline, while the preferred temperature varies across tasks and estimator families.

\begin{table*}[h]
\centering
\small
\setlength{\tabcolsep}{3.0pt}
\renewcommand{\arraystretch}{1.15}
\begin{tabular}{lcccccccccccc}
\toprule
& \multicolumn{3}{c}{\textbf{GSM8K}}
& \multicolumn{3}{c}{\textbf{MATH}}
& \multicolumn{3}{c}{\textbf{Countdown}}
& \multicolumn{3}{c}{\textbf{Sudoku}} \\
\cmidrule(lr){2-4}
\cmidrule(lr){5-7}
\cmidrule(lr){8-10}
\cmidrule(lr){11-13}

\textbf{Method}
& \textbf{ESPO} & $\boldsymbol{\Delta}$ & $\boldsymbol{P_+}$
& \textbf{ESPO} & $\boldsymbol{\Delta}$ & $\boldsymbol{P_+}$
& \textbf{ESPO} & $\boldsymbol{\Delta}$ & $\boldsymbol{P_+}$
& \textbf{ESPO} & $\boldsymbol{\Delta}$ & $\boldsymbol{P_+}$ \\
\midrule

$\boldsymbol{\tau=1}$
& 81.58
& \textcolor{green!50!black}{+1.00}
& \textcolor{green!50!black}{0.74}
& 34.45
& \textcolor{green!50!black}{+0.34}
& \textcolor{green!50!black}{0.51}
& 71.48
& \textbf{\textcolor{green!50!black}{+7.74}}
& \textcolor{green!50!black}{0.99}
& 83.84
& \textbf{\textcolor{green!50!black}{+5.26}}
& \textcolor{green!50!black}{0.98} \\

\addlinespace[2pt]

$\boldsymbol{\tau=2}$
& 81.58
& \textcolor{green!50!black}{+0.58}
& \textcolor{green!50!black}{0.69}
& 34.45
& \textcolor{green!50!black}{+1.57}
& \textcolor{green!50!black}{0.76}
& 71.48
& \textcolor{green!50!black}{+0.61}
& \textcolor{green!50!black}{0.51}
& 83.84
& \textcolor{green!50!black}{+0.95}
& \textcolor{green!50!black}{0.59} \\

\addlinespace[2pt]

$\boldsymbol{\tau=4}$
& 81.58
& \textcolor{red!65!black}{-0.88}
& \textcolor{red!65!black}{0.20}
& 34.45
& \textcolor{green!50!black}{+1.79}
& \textcolor{green!50!black}{0.81}
& 71.48
& \textcolor{green!50!black}{+3.64}
& \textcolor{green!50!black}{0.80}
& 83.84
& \textcolor{green!50!black}{+5.01}
& \textcolor{green!50!black}{0.89} \\

\bottomrule
\end{tabular}

\caption{
Sensitivity across fixed $\tau$ values at training generation length (256) for ELBO-based method. For each $\tau$, the best checkpoint is selected using the validation set. ESPO reports the average baseline test accuracy. $\Delta$ denotes the average test-accuracy difference relative to ESPO, and $P_+=P(\Delta>0)$ is the probability that the selected checkpoint outperforms ESPO.
}
\label{tab:tau-sensitivity-elbo}
\end{table*}

\begin{table*}[h!]
\centering
\small
\setlength{\tabcolsep}{3.0pt}
\renewcommand{\arraystretch}{1.15}
\begin{tabular}{lcccccccccccc}
\toprule
& \multicolumn{3}{c}{\textbf{GSM8K}}
& \multicolumn{3}{c}{\textbf{MATH}}
& \multicolumn{3}{c}{\textbf{Countdown}}
& \multicolumn{3}{c}{\textbf{Sudoku}} \\
\cmidrule(lr){2-4}
\cmidrule(lr){5-7}
\cmidrule(lr){8-10}
\cmidrule(lr){11-13}

\textbf{Method}
& \textbf{d2} & $\boldsymbol{\Delta}$ & $\boldsymbol{P_+}$
& \textbf{d2} & $\boldsymbol{\Delta}$ & $\boldsymbol{P_+}$
& \textbf{d2} & $\boldsymbol{\Delta}$ & $\boldsymbol{P_+}$
& \textbf{d2} & $\boldsymbol{\Delta}$ & $\boldsymbol{P_+}$ \\
\midrule

$\boldsymbol{\tau=1}$
& 80.8
& \textcolor{gray!50!black}{0.00}
& \textcolor{red!50!black}{0.48}
& 38.5
& \textcolor{green!50!black}{+0.8}
& \textcolor{green!50!black}{0.65}
& 51.2
& \textcolor{green!50!black}{+7.3}
& \textcolor{green!50!black}{0.97}
& 90.6
& \textcolor{red!50!black}{-0.5}
& \textcolor{red!50!black}{0.36} \\

\addlinespace[2pt]

$\boldsymbol{\tau=2}$
& 80.8
& \textcolor{green!50!black}{+1.2}
& \textcolor{green!50!black}{0.87}
& 38.5
& \textcolor{green!50!black}{+1.6}
& \textcolor{green!50!black}{0.70}
& 51.2
& \textcolor{green!50!black}{+0.6}
& \textcolor{green!50!black}{0.56}
& 90.6
& \textcolor{red!50!black}{-2.5}
& \textcolor{red!50!black}{0.07} \\

\addlinespace[2pt]

$\boldsymbol{\tau=4}$
& 80.8
& \textcolor{green!50!black}{+0.7}
& \textcolor{green!50!black}{0.75}
& 38.5
& \textcolor{green!50!black}{+0.6}
& \textcolor{green!50!black}{0.61}
& 51.2
& \textcolor{green!50!black}{+9.3}
& \textcolor{green!50!black}{0.99}
& 90.6
& \textcolor{red!50!black}{-3.6}
& \textcolor{red!50!black}{0.02} \\

\bottomrule
\end{tabular}

\caption{
Sensitivity across fixed $\tau$ values at training generation length for the trajectory-based method. For each $\tau$, the best checkpoint is selected using the validation set. d2 reports the average baseline test accuracy. $\Delta$ denotes the average test-accuracy difference relative to d2, and $P_+=P(\Delta>0)$ is the probability that the selected checkpoint outperforms d2.
}
\label{tab:tau-sensitivity-d2}
\end{table*}

\subsection{Results with best-test-checkpoint selection}\label{app:best-ckpt}

\begin{table*}[h]
\centering
\scriptsize
\setlength{\tabcolsep}{2.5pt}
\begin{tabular}{lcccccccccccc}
\toprule
& \multicolumn{3}{c}{\textbf{GSM8K}}
& \multicolumn{3}{c}{\textbf{MATH}}
& \multicolumn{3}{c}{\textbf{Countdown}}
& \multicolumn{3}{c}{\textbf{Sudoku}} \\
\cmidrule(lr){2-4}
\cmidrule(lr){5-7}
\cmidrule(lr){8-10}
\cmidrule(lr){11-13}
\textbf{Method}
& 128 & 256 & 512
& 128 & 256 & 512
& 128 & 256 & 512
& 128 & 256 & 512 \\
\midrule

\multicolumn{13}{l}{\textit{ELBO-based setting}} \\
\midrule

LLaDA (ESPO eval)
& 70.6 & 79.0 & 81.0
& 28.0 & 31.2 & 34.4
& 32.8 & 19.1 & 20.3
& 24.8 & 16.2 & 6.1 \\

+ ESPO
& 76.8 & 82.3 & 82.6
& 31.4 & 34.4 & 38.2
& 72.7 & 72.7 & 72.7
& \textbf{91.8} & 85.4 & 75.0 \\

$\tau$-ESPO
& \textbf{77.2}{\tiny\textcolor{green!50!black}{+0.4}}
& \textbf{82.5}{\tiny\textcolor{green!50!black}{+0.2}}
& \textbf{82.9}{\tiny\textcolor{green!50!black}{+0.3}}
& \textbf{31.4}{\tiny\textcolor{green!50!black}{+0.0}}
& \textbf{37.0}{\tiny\textcolor{green!50!black}{+2.6}}
& \textbf{39.0}{\tiny\textcolor{green!50!black}{+0.8}}
& \textbf{79.3}{\tiny\textcolor{green!50!black}{+6.6}}
& \textbf{80.9}{\tiny\textcolor{green!50!black}{+8.2}}
& \textbf{77.0}{\tiny\textcolor{green!50!black}{+4.3}}
& 91.3{\tiny\textcolor{red!65!black}{-0.5}}
& \textbf{89.1}{\tiny\textcolor{green!50!black}{+3.7}}
& \textbf{82.3}{\tiny\textcolor{green!50!black}{+7.3}} \\

\midrule
\multicolumn{13}{l}{\textit{Trajectory-based setting}} \\
\midrule

LLaDA (d2 eval)
& 68.7 & 75.2 & 78.5
& 27.8 & 33.0 & 36.8
& 18.4 & 19.9 & 16.8
& 11.5 & 6.9 & 5.8 \\

d2-StepMerge
& 73.4 & 81.4 & 81.8
& 29.4 & 36.6 & 39.4
& \textbf{53.1} & 41.0 & 44.1
& \textbf{90.8} & 62.7 & 37.0 \\

$\tau$-d2-StepMerge
& \textbf{74.5}{\tiny\textcolor{green!50!black}{+1.1}}
& \textbf{82.4}{\tiny\textcolor{green!50!black}{+1.0}}
& \textbf{84.9}{\tiny\textcolor{green!50!black}{+3.1}}
& \textbf{30.2}{\tiny\textcolor{green!50!black}{+0.8}}
& \textbf{36.8}{\tiny\textcolor{green!50!black}{+0.2}}
& \textbf{42.6}{\tiny\textcolor{green!50!black}{+3.2}}
& \textbf{60.5}{\tiny\textcolor{green!50!black}{+7.4}}
& \textbf{55.1}{\tiny\textcolor{green!50!black}{+14.1}}
& \textbf{50.0}{\tiny\textcolor{green!50!black}{+5.9}}
& 90.1{\tiny\textcolor{red!65!black}{-0.7}}
& \textbf{64.0}{\tiny\textcolor{green!50!black}{+1.2}}
& \textbf{50.6}{\tiny\textcolor{green!50!black}{+13.6}} \\

\bottomrule
\end{tabular}

\caption{
Test accuracy (\%) when the checkpoint is selected to maximize average test accuracy across generation lengths. Bold values denote the best performance within each setting, dataset, and generation length. Coloured values report the difference relative to the corresponding baseline (ESPO or d2-StepMerge).
}
\label{tab:generation-length}
\vspace{-1em}
\end{table*}

For comparison with the conventional best-test-checkpoint protocol, we repeat the evaluation without a held-out validation split. For each task and method, we select the checkpoint that maximizes the average test accuracy across generation lengths and report its performance at each length in Table~\ref{tab:generation-length}. This mirrors the selection criterion used in our main evaluation, but selects directly on the reported test data. The resulting numbers are generally more optimistic, motivating our use of held-out checkpoint selection in the main experiments.

\subsection{Gradient-distance measurement}\label{app:grad}

\paragraph{Candidate gradients.}
All estimators considered here average the same type of per-order block gradient, $\nabla_\theta\log\pi_\theta^\sigma(y_b)$, but under different distributions over orders. For each block, we draw disjoint sets of orders for the two candidate estimators and for the reference. The uniform candidate, $g_u$, averages $K$ orders sampled uniformly and corresponds to the ELBO gradient at matched compute. The confidence candidate, $g_c^\tau$, averages $K$ orders sampled from $q_c^\tau$. We use $K=4$ for both candidates, matching the sampling budget used by the estimator, with the same block segmentation.

\paragraph{Reference gradient.}
We compare both candidates to a higher-budget approximation $g^\star$ of the posterior-measure gradient. The reference is constructed by self-normalized importance sampling from $K_{\mathrm{ref}}=64$ independent draws under the fixed proposal
\[
\nu_\star
=
\tfrac{1}{2}\,\Unif(S_L)
+
\tfrac{1}{2}\,q_c^{\tau_0},
\qquad
\tau_0=2.
\]
The proposal is held fixed for all candidate temperatures, so the reference does not change as $\tau$ varies. Its mixture form covers both the uniform and confidence-based regimes and avoids constructing the reference from either candidate sample set. Because the confidence component is fixed at $\tau_0=2$, the proposal is not perfectly symmetric with confidence candidates at other temperatures; we return to this limitation below. Across the measured blocks, the effective sample size of the reference ranges from approximately $15$ to $30$ out of the $64$ draws.

\paragraph{Distances without materializing gradients.}
The full per-order gradients contain approximately $P\approx 8\times10^9$ parameters and cannot be materialized simultaneously. We therefore compress each per-order gradient $v_j\in\mathbb{R}^P$ with a signed random hash into $\phi(v_j)\in\mathbb{R}^m$ using CountSketch \citep{charikar2002countsketch,weinberger2009feature}, which preserves inner products in expectation; we use $m=10^4$.

Let $\{v_j\}$ denote the pooled set of per-order gradients used by the candidates and reference. Each estimator can then be written as a weighted combination
\[ \hat g=\sum_j c_j v_j, \] with zero coefficients for samples not used by that estimator. The candidate weights are uniform within their respective sample sets, while the weights of $g^\star$ are the self-normalized importance weights. Defining the sketched Gram matrix
\[
G_{jl}
=
\left\langle
\phi(v_j),\phi(v_l)
\right\rangle,
\]
the squared distance between an estimator and the reference is approximated by
\[
\|\hat g-g^\star\|^2
\approx
(c-c^\star)^\top G(c-c^\star),
\]
without explicitly forming a full $P$-dimensional gradient. All gradients used in this analysis are full-parameter gradients.

\paragraph{Reporting.}
For each block and temperature, we report the relative squared distance
\[
R_\tau
=
\frac{\|g_c^\tau-g^\star\|^2}
     {\|g_u-g^\star\|^2}.
\]
Values below one indicate that the confidence estimator is closer to the reference gradient than the matched-compute ELBO estimator. We aggregate these ratios across blocks using the geometric mean, and additionally report the median and the fraction of blocks for which $R_\tau<1$. We evaluate $64$ blocks per task.

\paragraph{Validation and limitations.}
We validate the sketch-based computation on a small enumerable model for which full autograd gradients can be accumulated explicitly. Sketched squared distances agree with explicitly computed distances to approximately $10^{-2}$, and the same calculation using the exact Gram matrix agrees to approximately $10^{-5}$. The per-order log densities entering the importance weights also agree with an independent replay of the proposal to approximately $10^{-4}$. We additionally tested restricting the comparison to the output head, but found that it poorly reproduces full-parameter distances (rank correlation $\approx0.2$), and therefore do not use this approximation.

The measurement nevertheless has two important limitations. First, $g^\star$ is itself a finite-sample importance-sampling estimate rather than the exact posterior gradient. Consequently, error in the reference can affect both distances in $R_\tau$, and the reported ratios should be interpreted as relative distances to a high-budget reference rather than exact distances to the true gradient. Second, although the reference proposal is fixed across the temperature sweep, its confidence component uses $\tau_0=2$. The temperature minimizing the measured distance therefore retains some dependence on this choice. We observe this dependence to be mild in our measurements, while the independent ESS diagnostic of Figure~\ref{fig:tau-ess}, which does not use $g^\star$, identifies the same broad temperature region.

\subsection{Gradient distance for the practical estimator}\label{app:practical-grad}

The candidates of Appendix~\ref{app:grad} average per-order gradients drawn from $q_c^\tau$ and from
$\Unif(S_L)$, and therefore measure the error of the order-measure gradients $g_{q_c^\tau}$ and $g_u$.
As shown in Appendix~\ref{app:tau_espo_event}, practical $\tau$-ESPO instead has expected update
$\widetilde g_\tau$, which corresponds to the reveal-event measure $d_\tau^{\mathrm{ESPO}}$ and is not
in general equal to $g_{q_c^\tau}$. Since $\tau$ is selected before RL by the ESS of the reveal-order
measure, we verify that the same selection remains appropriate for the estimator that is actually
trained.

\paragraph{Candidate gradients.}
We keep the measurement setup of Appendix~\ref{app:grad} unchanged: the same frozen LLaDA-8B
generations, blocks of $32$ tokens, the same reference $g^\star$ obtained by self-normalized importance
sampling from $K_{\mathrm{ref}}=64$ draws under the fixed proposal $\nu_\star$, and the same CountSketch
compression with $m=10^4$. Two elements change. First, the candidates are now the two mask-based
estimators: ESPO, $\hat g_u$, and practical $\tau$-ESPO, $\hat g_c^\tau$. Both are evaluated on the
\emph{same} sampled masks, so they differ only in the credit assigned to each masked position,
$1/|m|$ for ESPO and $q^\tau_{c,i}(m)$ for practical $\tau$-ESPO, following the modification described in
Section~\ref{subsec:exp_setup}.
Second, each candidate averages $16$ antithetic mask pairs rather than $K=4$ samples, which reduces the
Monte Carlo contribution to the measured distances, and we evaluate $128$ blocks per task.

\paragraph{Reporting.}
In analogy with $R_\tau$, we report the relative squared distance
\begin{equation}\label{eq:practical-ratio}
R_\tau^{\mathrm{ESPO}}
=
\frac{\|\hat g_c^\tau-g^\star\|^2}
     {\|\hat g_u-g^\star\|^2},
\end{equation}
aggregated across blocks by the geometric mean. Values below one indicate that the practical confidence-weighted update is closer to the
high-budget reference than ESPO at matched masks. This quantity measures directly the discrepancy of
interest, the distance between the practical update and the posterior-measure gradient, without having
to estimate $\chi^2(d_\star\|d_\tau^{\mathrm{ESPO}})$.

\begin{figure}[h]
\centering
\includegraphics[width=.5\linewidth]{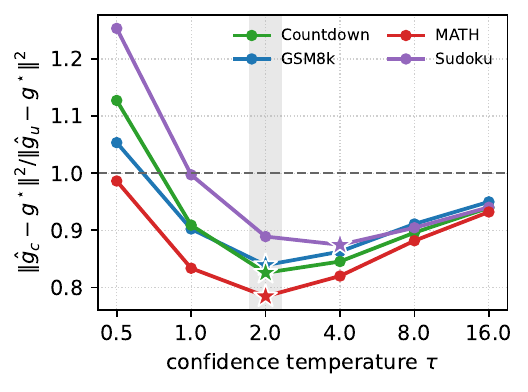}
\caption{Squared distance of the practical $\tau$-ESPO gradient $\hat g_c^\tau$ to the reference
$g^\star$, relative to ESPO ($\hat g_u$) on the same masks ($16$ antithetic mask pairs, $128$ blocks per
task, geometric mean over blocks; lower is better). Stars mark each curve's optimum; the grey band marks
the temperature selected by the ESS.}
\label{fig:practical-grad}
\end{figure}

\paragraph{Results.} Figure~\ref{fig:practical-grad} shows $R_\tau^{\mathrm{ESPO}}$
across temperatures. For $\tau\ge2$ the practical estimator is closer to the reference than ESPO on all
four tasks, with confidence intervals below one. The error is minimized at $\tau=2$ on GSM8K, MATH and
Countdown, and at $\tau=4$ on Sudoku. The profiles are
therefore minimized in the same temperature region identified by the ESS diagnostic of
Figure~\ref{fig:tau-ess}, and reproduce the pattern of Figure~\ref{fig:tau-grad}, including Sudoku as
the single task where the ESS temperature is not the exact minimizer. The two tails behave as expected
from the event-space description of Appendix~\ref{app:tau_espo_event}: as $\tau$ grows,
$q_c^\tau(\,\cdot\mid m)$ approaches the uniform credit and $R_\tau^{\mathrm{ESPO}}$ returns to one,
while at $\tau=0.5$ the advantage disappears because nearly all credit is placed on a single masked
position. This supports the use of the ESS criterion for selecting $\tau$ in practical $\tau$-ESPO, and
the choice $\tau\in\{1,2,4\}$ used in the RL experiments.

\subsection{Synthetic validation}\label{app:synth}

To verify the identities and approximations used throughout the paper independently of Monte Carlo error, we construct a small synthetic model for which all reveal orders can be enumerated exactly. The model has $L=6$ positions and a binary vocabulary, with conditionals controlled by a single parameter that varies the degree of order dependence from nearly order-invariant to strongly order-sensitive. Since $6!=720$, all quantities can be computed by direct summation over reveal orders.

Across this sweep, the posterior-gradient identity of Proposition~\ref{prop:posterior-gradient} and the covariance representation underlying Proposition~\ref{thm:gap} hold to numerical precision. The corresponding block factorization identities also hold to numerical precision. The bound in \eqref{eq:bound} remains within a factor of approximately $1.8$--$6$ of the exact gradient gap across the sweep, indicating that it captures the scale of the discrepancy rather than serving only as a vacuous upper bound.

The synthetic model also allows us to verify the ESS diagnostic directly. When samples are drawn from a uniform proposal and reweighted toward the posterior, the empirical ratio $\Neff/K$ converges to the asymptotic value $1/(1+\chi^2)$ predicted by Proposition~\ref{prop:ess}. At small sample budgets the resulting estimator remains noisy, however: its error decreases from $0.67$ at $K=4$ to $0.14$ at $K=1024$. This illustrates why directly estimating the posterior gradient by importance sampling is impractical at the budgets used during RL.

Finally, the optimal confidence temperature is generally interior rather than concentrated at either extreme, with $\tau^\star\in[1,2]$ across the sweep. This mirrors the behavior observed in the ESS experiments of Section~\ref{sec:measure}.

\end{document}